\documentclass{article}

    \usepackage[preprint]{neurips_2024}

\usepackage[utf8]{inputenc} % allow utf-8 input
\usepackage[T1]{fontenc}    % use 8-bit T1 fonts
\usepackage{hyperref}       % hyperlinks
\usepackage{url}            % simple URL typesetting
\usepackage{booktabs}       % professional-quality tables
\usepackage{amsfonts}       % blackboard math symbols
\usepackage{nicefrac}       % compact symbols for 1/2, etc.
\usepackage{microtype}      % microtypography

\usepackage{subfigure}
\usepackage{CJKutf8}
\usepackage{makecell}
\usepackage{graphicx}
\usepackage{tabularx}
\usepackage{colortbl}
\usepackage{diagbox}
\usepackage{algorithm}
\usepackage{times}
\usepackage{latexsym}
\usepackage{threeparttable}
\usepackage[T1]{fontenc}
\usepackage{multirow, multicol}
\usepackage{algpseudocode}
\usepackage{enumitem}
\usepackage{inconsolata}
\usepackage{xcolor}

\usepackage{amsthm,amsmath,amssymb}
\usepackage{mathrsfs}

\usepackage{longtable}
\usepackage{ltxtable}
\usepackage{xtab}

\usepackage{wrapfig}

\definecolor{myblue}{rgb}{0.73, 0.85, 0.95}

\newcommand{\TT}[1]{\textcolor{black}{#1}}

\title{
Dial2Lang: Distilling Linguistic Memory for Emergent Language and Zero-Shot Transfer with LLMs
}

\author{%
 \textbf{Xinghai Wei\textsuperscript{1}},
 \textbf{Tingting Yuan\textsuperscript{2}\thanks{Corresponding author.}},
 \textbf{Jie Yuan\textsuperscript{1}},
 \textbf{Hwei-Ming Chung\textsuperscript{3}},
 \textbf{Xiaoming Fu\textsuperscript{4}}
\\
 \textsuperscript{1}Beijing University of Posts and Telecommunications,\\
 \textsuperscript{2}IMC Krems University of Applied Sciences,\\
 \textsuperscript{3}Zhuhai Fudan Innovation Research Institute \& Fudan University,\\
 \textsuperscript{4}University of Göttingen
\\
\texttt{junjuntvt@bupt.edu.cn, tingting.yuan@imc.ac.at}\\
}

\begin{document}

\maketitle

\begin{abstract}
% Enabling LLM-based agents to develop and share emergent language is a key challenge for scalable multi-agent systems.
Enabling agents to develop and share emergent language is a key challenge for scalable multi-agent systems, particularly in the context of large language models (LLMs).
Existing approaches either require predefined symbolic language specifications or rely on raw dialogue that lacks the abstraction needed for stable and transferable linguistic conventions.
We present \textbf{Dial2Lang}, a novel memory-driven framework in which agents iteratively distill interaction histories into role-specific linguistic insights — without any parameter updates or prior language knowledge.
% Dial2Lang maintains two complementary memory components: \textit{fine-grained dialogue records} and \textit{periodically generated high-level insights}, which together guide agents toward structured, compositional communication. 
% We further introduce three language transfer schemes that allow new agents to acquire an established communication protocol via memory sharing alone, achieving zero-shot coordination. 
Experiments on the referential game and SwarmBench demonstrate that Dial2Lang achieves at least a 16\% improvement in task success rate over prior LLM-based emergent language methods, yields more compositional and consistent language, and enables language transfer using as little as 0.3\% of the tokens required for relearning from scratch. Our results reveal that (i) rule-based prior knowledge can harm long-term language evolution by constraining linguistic exploration, and (ii) the speaker's insights are the dominant driver of language emergence. Dial2Lang provides a foundation for scalable, training-free cooperative communication among LLM agents.

\end{abstract}

\section{Introduction}
Emergent communication (EC) \citep{yuan2023dacom, li2022pmic, lo2024learning, hulearning} has been widely studied in multi-agent systems, referring to the spontaneous development of symbolic protocols among cooperating agents for coordination and task completion. However, as tasks grow more complex and require systematic generalization, such protocols often lack the structure needed to generalize beyond specific agents or contexts \citep{chaabouni2020compositionality, auersperger2022defending}. This motivates a stronger notion of communication, where protocols exhibit structured and compositional properties that support generalization across agents and tasks—referred to as \textit{emergent language} (EL) \citep{yaolinking, li2020emergent, papadimitriou2020learning, peters2025emergent}.

Many prior methods, typically grounded in multi-agent reinforcement learning (MARL), are not explicitly designed for EL. As they prioritize task success over linguistic structure, the resulting communication protocols often lack compositionality, generalization, and interpretability \citep{yaolinking, chaabouni2021emergent, bullard2021quasi, graesser2019emergent}.
% These protocols are often opaque and rely on idiosyncratic meaning–message mappings, limiting generalization beyond training partners \citep{bullard2021quasi, cope2024learning, graesser2019emergent, shi2023cooperation}.
% As a result, these protocols are largely opaque to humans and difficult to interpret, debug, or improve.
% Moreover, the mapping between meanings and messages is often idiosyncratic, which limits generalization beyond the training partners \citep{bullard2021quasi, cope2024learning, graesser2019emergent, shi2023cooperation}.
Moreover, linguistic knowledge is implicitly encoded in co-adapted parameters, making it difficult to disentangle or transfer across agents \citep{cope2024learning}. Consequently, zero-shot language transfer remains challenging, limiting scalability and flexibility.

% Early studies of EC largely arose within multi-agent reinforcement learning (MARL) environments.
% In this setting, agents engage in repeated interactions to discover discrete messages that convey task-relevant information, in which messages are optimized for task completion rather than linguistic structure. 
% As a result, despite being effective for coordination, the learned languages often lacked structure and compositionality \citep{yaolinking, chaabouni2021emergent}, making them largely opaque to humans and difficult to interpret, debug, or improve. Moreover, the mapping between meanings and messages is often arbitrary, limiting generalization beyond the training partners \citep{bullard2021quasi, cope2024learning, graesser2019emergent, shi2023cooperation}. 
% In such settings, linguistic knowledge emerges implicitly through parameter updates that are tightly co-adapted to specific agent pairs.
% It is extremely difficult to isolate the communication language and integrate it into a new agent without disrupting the agent’s original behavior.
% As a result, achieving zero-shot language transfer without training remains challenging, limiting scalability and flexibility in multi-agent systems.

Pre-trained on large-scale natural language corpora, large language models (LLMs) inherently encode strong inductive biases toward linguistic structure \citep{galke2023makes, sarkar2025training}, 
making them a promising platform for developing structured and interpretable EL.
Recent work leverages the ability of LLMs to learn an EL from dialogue—whether with humans or other LLMs—enabling adaptation without parameter updates \citep{ueda2025exploring, zhang2024large, kouwenhoven2025searching, kouwenhoven2025shaping, ashery2025emergent}.
% The rise of large language models (LLMs) offers a new perspective for addressing these challenges.
% Some work work leverage that LLMs can learn from dialogues—whether with humans or other LLMs—enabling adaptation without parameter updates \citep{wang2023survey, ueda2025exploring, zhang2024large}.
% Additionally, pre-trained on large-scale natural language corpora, LLMs inherently encode strong inductive biases toward linguistic structure \citep{kouwenhoven2025searching, galke2023makes, sarkar2025training}. 
% These biases promote the emergence of compositional representations that are largely human-interpretable \citep{kouwenhoven2025shaping}, making LLMs a promising platform for developing structured and interpretable emergent languages\footnote{In this work, "emergent language" means generated messages from the EC speaker.}. 
These approaches sidestep parameter updates but rely on (a) predefined symbolic language specifications \citep{kouwenhoven2025searching, kouwenhoven2025shaping}, which constrain expressivity and adaptability, or (b) raw dialogue histories \citep{ashery2025emergent}, which are noisy, context-dependent, and lack higher-order abstraction. As a result, agents either rely on rigid, hand-crafted structures or fail to converge to stable and transferable conventions.
% However, current LLM-based approaches suffer from several limitations. 
% \TT{
% First, some methods rely on predefined symbolic language specifications (i.e., fixed meaning–message mappings), which are difficult to obtain in realistic settings. Second, the others primarily depend on raw dialogue, which is inherently local, noisy, and highly context-dependent. Without abstraction or high-level summarization across interactions, stable linguistic regularities are hard to extract, resulting in poorly structured and inefficient emergent languages.} Finally, these approaches do not support language transfer across agents, limiting scalability—particularly when new agents must rapidly acquire an established communication protocol.

% We identify the key bottleneck in LLM-based EL not as agent capacity, but as the quality of linguistic knowledge maintained across interactions. 
We argue that, beyond model capacity, a central bottleneck in LLM-based EL lies in how linguistic knowledge is represented and maintained across interactions.
Human language acquisition is shaped not by raw experience alone, but by abstraction, hypothesis formation, and iterative refinement \citep{mu2021emergent, kobrock2025agents}. Motivated by this, we propose Dial2Lang, which distills dialogue histories into structured linguistic memory capturing both concrete usage and abstract regularities.
Dial2Lang is a memory-driven framework for efficient language emergence and cross-agent transfer with LLMs. Our main contributions are:
\begin{itemize}[itemsep=0pt, parsep=0pt, topsep=1pt, leftmargin=20pt]
% leftmargin=*,
    \item By leveraging LLM reasoning, Dial2Lang distills high-level insights from dialogues into role-specific linguistic memory, enabling structured language emergence without predefined symbolic language specifications.
    % hand-crafted symbolic language definitions.
    \item To the best of our knowledge, Dial2Lang is the first work to study LLM-based emergent language transfer. 
    % Whereas prior work focuses on MARL settings with parameter-based transfer, LLM-based settings introduce new challenges, as adapting large models is computationally expensive and limits scalability, motivating training-free solutions.
    By providing new agents with transferable linguistic knowledge distilled from linguistic memory,
    Dial2Lang enables zero-shot language transfer without additional interactions or parameter updates.
    % \item We show that Dial2Lang scales across tasks and agent populations, maintaining robust language emergence and transfer even as new agents join the system. It has a 16\% improvement in task success rates and more compositional and consistent emergent languages.
    \item We provide extensive analyses to explore various facets of Dial2Lang, demonstrating its effectiveness. 
    % Our results show that Dial2Lang improves task success rates, yields more compositional and consistent language, and remains robust to the introduction of new agents, indicating strong scalability.
    Dial2Lang consistently outperforms baselines in task success, compositionality (TopSim), and consistency (homonymy and synonymy) across three frontier LLMs (Qwen3-max, Deepseek-V3, and ChatGPT-5), and remains robust to newly introduced agents, demonstrating strong scalability.
    % Our project can be accessed via the following link: \url{https://anonymous.4open.science/r/Dial2Lang-80B1}.
\end{itemize}

\section{Related Work}

\textbf{Emergent Language}:
EL studies how agents develop task-oriented communication protocols through interaction, without explicit design or supervision \citep{chaabouni2019anti, chaabouni2021emergent}.
It can be viewed as a stricter form of EC, where communication must not only support task success but also exhibit compositional, systematic, and transferable structure \citep{peters2025emergent}. 
Prior work has shown that effective communication often requires agents to form higher-level abstractions of the environment to enable adaptive and generalizable coordination \citep{mu2021emergent, kobrock2025agents}.
Beyond task coordination, EL has also been explored as a source of transferable linguistic knowledge. 
For example, \citet{yaolinking} and \citet{li2020emergent} show that knowledge acquired through EL pretraining can benefit downstream task performance.
% introduce a corpus transfer mechanism that leverages communication protocols learned in referential games to improve downstream task performance.
% \citet{li2020emergent} show that knowledge acquired through EC pretraining can benefit few-shot machine translation. 
More recently, LLMs have introduced a new paradigm for EL, in which language emerges through in-context learning rather than explicit training \citep{kouwenhoven2025searching, kouwenhoven2025shaping, ashery2025emergent}.
However, current LLM-based EL methods either rely on predefined symbolic language specifications or on raw dialogue, which lacks the stable and abstractions needed for effective communication.
To address this limitation, we introduce a linguistic memory that incorporates high-level insights to facilitate effective language emergence.

\textbf{Language Transfer}:
% Language transfer investigates how newly introduced agents can rapidly acquire previously learned language to achieve zero-shot coordination \citep{li2023cooperative, hu2021off}.
Language transfer investigates how newly introduced agents can rapidly \TT{adapt to an established EL} to achieve zero-shot coordination \citep{li2023cooperative, hu2021off}.
\TT{
Language transfer has primarily been studied in MARL settings, where agents acquire a learned EL through neural network updates. In this setting, transfer is typically achieved by reusing or fine-tuning model parameters for newly introduced agents \citep{cope2024learning, martinez2025context, li2024context, andreas2017translating, levy2025unsupervised}.
However, such approaches are less suitable for LLM-based agents due to the high computational cost of parameter updates and their limited scalability to large models. In contrast, Dial2Lang enables language transfer without parameter updates by introducing only a small amount of textual linguistic knowledge into the context of new agents.
}
% \citet{chaabouni2020compositionality, li2024language} demonstrates that compositionality facilitates language transfer, showing that more compositional languages are more easily acquired by new learners. 
% \cite{cope2024learning} introduces behavior cloning for language transfer, enabling newly added agents to acquire linguistic knowledge by imitating previously generated messages.
% CORAL \citep{martinez2025context} introduces a pre-trained information agent to convey transferable contextual knowledge. 
% Similarly, \citet{li2024context} proposes a context-aware communication scheme that ensures personalized messages can be interpreted by different agents.
% The aforementioned language transfer strategies primarily focus on MARL settings and largely rely on model parameter updates, which incur substantial computational overhead in the context of LLMs. 
% In contrast, by leveraging LLMs' strong capability, Dial2Lang achieves language transfer without parameter updates by introducing only a small amount of textual linguistic knowledge into the new agents' context.

\textbf{Memory Mechanisms in LLM}:
Memory is a critical component of modern AI systems, as it enables context-rich responses, reduces hallucinations, improves data processing efficiency, and facilitates the self-evolution of intelligent agents \citep{shinn2023reflexion, shan2025cognitive, zhang2025survey, hu2025memory}.
TiM \citep{liu2023think} performs post-thinking and incorporates both historical and new thoughts to update the memory after each response. 
% This design allows the system to maintain an evolving memory state while mitigating redundant reasoning.
ChatDB \citep{hu2023chatdb} employs an integrated SQL database to support precise multi-hop reasoning and persistent knowledge manipulation through structured queries.
% MemoryBank \citep{zhong2024memorybank} introduces a long-term memory module that selectively reinforces or forgets information over time while modeling user personality, resulting in more human-like recall and adaptability in LLM-based agents.
Inspired by multi-level memory hierarchies in operating system design, \citet{packer2023memgpt} propose MemGPT, which intelligently manages multiple storage tiers to effectively extend the usable context beyond the inherent limitations of an LLM’s context window. This design philosophy is also reflected in recent works \citep{xu2025everything, rasmussen2025zep, markovic2025optimizing}.
In this paper, we present the first study that incorporates memory into EL with LLM-based agents and demonstrate that memory facilitates zero-shot language transfer.

\section{Method}

\begin{figure}
    \centering
    \includegraphics[width=0.85\linewidth]{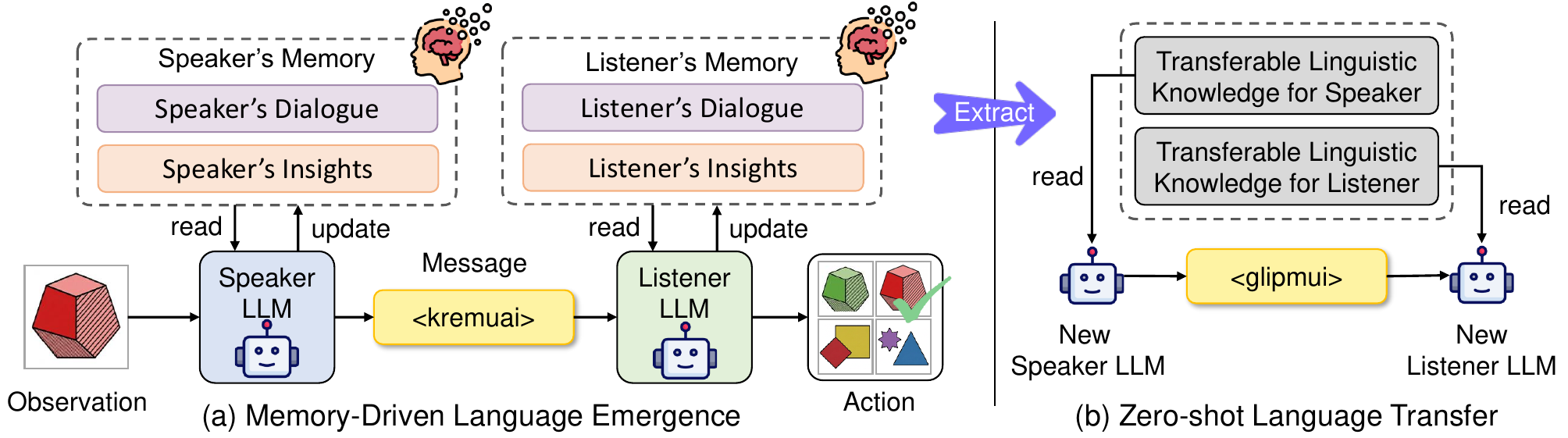}
    \caption{Overview of Dial2Lang. We take the referential game as an example, where the speaker and listener collaborate to identify the target object from a candidate set.}
    \label{fig:overview}
    \vspace{-1em}
\end{figure}

\subsection{Problem Formulation}
We consider a cooperative multi-agent task in which agents aim to gradually develop a stable language capable of solving the task through repeated communication. 
We consider two asymmetric roles, namely speaker and listener. Note that a single agent can assume both roles simultaneously. For simplicity, we focus on a single speaker–listener pair in this section.
% % We consider a cooperative setting with two roles: speaker and listener, where a single agent may assume both roles.
In the $t$-th interaction, the speaker receives a local observation $o^{spk}_t$ from the environment and generates a message $m_t$. The listener then receives $m_t$ and selects an action $a_t$ based on the message and its own local observation $o^{lst}_t$. The agents then receive environmental feedback $f_t$.

\subsection{Implicit Language Emergence via Iterative Memory Updates}
\label{sec:ec_process}
Unlike prior work that embeds linguistic knowledge directly into model parameters, we formulate EL as a process entirely mediated by linguistic memory. In this setting, both the speaker and the listener are instantiated as fixed LLMs, with no parameter update during interaction. 
Consequently, all linguistic knowledge must be constructed and stored through the linguistic memory. Linguistic memory is represented in textual form, which can be read by the LLM and utilized as contextual input for message generation and interpretation.
% Under this design, meaningful language does not arise from parameter update, but from linguistic memory that is continuously constructed, managed, and updated across interactions.
% Unlike prior work that embeds linguistic knowledge directly into model parameters, we assume that both speaker and listener are fixed model, and all linguistic knowledge must be represented through the language memory $\mathcal{M}$. Here, language memory is represented in textual form, which can be read by the model and used as contextual input for message generation and interpretation. The language memory is continuously updated during 
% The workflow of Dial2Lang can be viewed as the dynamic management and updating of the language memories of the speaker and listener. Through the collection of dialogue records collection and the generation of insights, meaningful language emerges over interactions.
% To support effective language emergence, the linguistic memory is designed to contain two distinct types of information.

Drawing inspiration from findings in linguistics and cognitive science, which suggest that human language acquisition relies on extensive experiential input and abstraction over the world \citep{tenenbaum2011grow, yu2007rapid, kobrock2025agents}, we equip the linguistic memory with two distinct types of information: \textit{(i)} fine-grained dialogue, which preserves instance-level interaction records to provide grounded evidence of language use, and \textit{(ii)} high-level insights, which abstract regularities, hypotheses, and structural patterns from recent interactions. 
Each agent maintains role-specific insights plus previous  dialogue, as shown in Fig. \ref{fig:overview} (a).
By jointly maintaining and updating these two forms of information, Dial2Lang enables language to progressively evolve from unstructured signals into a coherent, meaningful communication protocol.

% Numerous studies in linguistics and cognitive science suggest that human language acquisition relies on extensive experiential input and an abstraction process of the world. For example, children gradually build mappings between linguistic forms and meanings in their minds through continuous exposure to speech, semantics, and context \citet{tenenbaum2011grow, yu2007rapid, kobrock2025agents}. Inspired by this observation, we introduce two types of information in the language memory: fine-grained dialogue records that contains accumulated interaction history, and periodically generated high-level insights.

% Consequently, the context is represented as:
% \begin{equation}
%     \mathcal{C}_t=(\mathcal{D}_t, \mathcal{I}_t)
% \end{equation}
% where $\mathcal{D}_t$\footnote{We use the subscript $t$ to denote the elements associated with the $t$-th interaction.} denotes the dialogue memory that contains accumulated interaction records, and $\mathcal{I}_t$ represents the periodically generated insights.

% We organize the interaction process into rounds, where each round consists $T$ consecutive interactions between the speaker and the listener. While dialogue memory is updated after every interaction, higher-level insights are generated only at the end of each round.

\textbf{Dialogue Update}.
Dialogue provides concrete, instance-level grounding for language use.
It is implemented as a sequence of past interaction records, denoted as $\mathcal{D}_t^x=\{d_1^x,…,d_{t-1}^x\}$,
where each record $d_i^x$ corresponds to the $i$-th interaction and is defined as a tuple $d_i^x = (o_i^x, m_i, f_i)$, $x \in \{spk, lst\}$.
% . Each record $d_t$ contains the information from the corresponding interaction, expressed as $d_t=(o_t, m_t, r_t)$. 
% After each interaction, the new record is formed and added to $\mathcal{D}$.
After each interaction, a new record is constructed and appended to the dialogue.
% The speaker and the listener share the same dialogue.

\begin{wrapfigure}{r}{0.55\textwidth}
\vspace{-1em}
    \centering
    \includegraphics[width=1\linewidth]{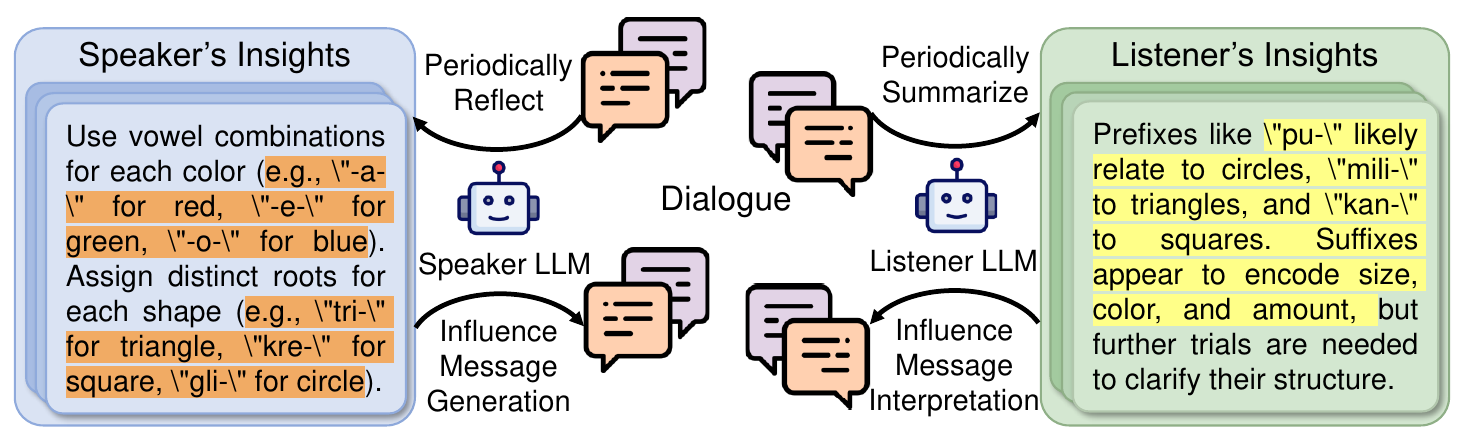}
    \vspace{-1em}
    \caption{Insights are generated periodically based on records from dialogue in the latest round. In this process, the speaker focuses on reflection (e.g., error analysis and encoding suggestions, marked in \colorbox[rgb]{0.94, 0.67, 0.39}{orange}), while the listener focuses on summarization (e.g., hypothesizing character-meaning mappings, marked in \colorbox[rgb]{1,1,0.53}{yellow}). We give an example in Table \ref{tab:case_study} in Appendix \ref{sec:examples}.}
    \label{fig:insight_generation}
    
\end{wrapfigure}

\textbf{Insight Generation}.
Insights capture abstract linguistic regularities beyond individual interactions.
We organize the language emergence process into multiple rounds, each consisting of $T$ consecutive interactions between the speaker and the listener.
At the end of each round, the two agents perform reasoning over the records in the latest round to generate high-level insights.
% generate high-level insights based on the dialogue record in the latest round.
% After every $T$ interactions, the two players perform an abstraction, extracting structured patterns and high-level insights from the most recent $T$ experiences.
Given that the speaker and listener play distinct roles in language emergence, we guide both agents to focus on different language-related aspects, and the insights from these two agents are generated independently, as shown in Fig. \ref{fig:insight_generation}. 
Specifically, the speaker focuses on crafting structured, consistent messages. We guide it to \textit{reflect} on past records to identify errors (e.g., ambiguity, contradiction, etc.) and provide suggestions for language improvement. 
The listener, on the other hand, focuses on interpreting the meanings conveyed by messages. We therefore guide it to \textit{summarize} potential encoding patterns and character-meaning mappings. 
We achieve this by prompting these two agents with distinct instructions, as shown in Appendix \ref{sec:prompts}.
Formally, let $k=\lfloor (t-1)/T \rfloor+1$ denote the current round, we represent the accumulated insights of the speaker and the listener as $\mathcal{I}_t^{spk}=\{ z_1^{spk},...,z_{k-1}^{spk} \}$ and $\mathcal{I}_t^{lst}=\{ z_1^{lst},...,z_{k-1}^{lst} \}$, where $z_i^{spk}$ and $z_i^{lst}$ denote the textual reflection and summarization in the $i$-th round, respectively. 
% Based on this design, we further decompose $\mathcal{I}_t$ into two components: $\mathcal{I}_t=\{\mathcal{I}_t^{spk}, \mathcal{I}_t^{lst}\}$, where $\mathcal{I}_t^{spk}$ and $\mathcal{I}_t^{lst}$ represent the thought sets of the speaker and listener, respectively.
% The $k$-th thoughts in round $t=kT$ are denoted as:
% \begin{equation}
%     z_k^{spk}=\Phi_{\theta}^{spk}(e_{(k-1)T+1},...,e_{kT})
% \end{equation}
% \begin{equation}
%     z_k^{lst}=\Phi_{\phi}^{lst}(e_{(k-1)T+1},...,e_{kT})
% \end{equation}
% where $\Phi_{\theta}^{spk}$ and $\Phi_{\phi}^{lst}$ denote the reflection and summarization operations applied by the speaker and the listener, respectively.
% The update of the set of thoughts is represented as:
% $$ \mathcal{I}_{t+1}=\left\{
% \begin{aligned}
% &\mathcal{I}_t \cup \{z_k\}, &t=kT, \\
% &\mathcal{I}_t, &\text{otherwise}. \\
% \end{aligned}
% \right.
% $$
Note that the generation of such insights is entirely based on existing information. It is expected that these insights will provide useful information on language structure, character combinations, and other relevant aspects that support future language evolution. 

% \begin{figure}
%     \centering
%     \includegraphics[width=0.95\linewidth]{fig/reflection.jpg}
%     \caption{Thoughts generation}
%     \label{fig:placeholder}
% \end{figure}

\textbf{Memory-Conditioned Message Generation and Interpretation}.
During interaction, the speaker and the listener maintain their own linguistic memory, denoted as $\mathcal{M}_t^{spk}=\{ \mathcal{D}^{spk}_t, \mathcal{I}_t^{spk} \}$ and $\mathcal{M}_t^{lst}=\{ \mathcal{D}^{lst}_t, \mathcal{I}_t^{lst} \}$.
% , as illustrated in Fig. \ref{fig:overview}.
% Here, both agents share the same dialogue, while their insight components differ due to role-specific reflection (speaker) and summarization (listener).
These memories are serialized as text and injected into the LLM input as part of the context.
% In the $t$-th interaction, the speaker generates the message $m_t$ based on the target object $o_t$ and its context  $\mathcal{C}_t^{spk}$, while the listener selects one object $\hat{o}_t$ based on the received message $m_t$, the candidate set $\mathcal{S}_t$, and its context $\mathcal{C}_t^{lst}$.
% $m_t=\pi_{\theta}(o_t, \mathcal{C}_t^{spk})$, and the listener selects $\hat{o}_t=\pi_{\phi}(m_t, \mathcal{S}_t, \mathcal{C}_t^{lst})$ based on the message content. 
Through repeated interaction and memory update, messages and interpretations gradually become more structured and consistent without any parameter updates. In other words, the language implicitly emerges from $\mathcal{M}_t^{spk}$ and $\mathcal{M}_t^{lst}$.
% messages and interpretations gradually become more structured and consistent, giving rise to an emergent language shared by the two players.
% Since all linguistic knowledge is embedded in $\mathcal{C}_t^{spk}$ and $\mathcal{C}_t^{lst}$, language emerges over time without the need to modify the model parameters. In other words, the language strategy implicitly emerges from $\mathcal{C}_t$.
% This establishes a context-driven communication system, where language emerges through iterative grounding between experience and high-level thoughts.
Note that the linguistic memory grows with newly accumulated records and periodically generated insights as the interaction proceeds. Therefore, embedding the full memory content into the context is not efficient.
Prior work introduces retrieval mechanisms \citep{wang2025leveraging, zhang2025bridging, park2023generative} to prune unnecessary memory segments.
% In this work, we adopt the scoring function for record retrieval:
% \begin{equation}
%     score=\alpha \times relevance + (1-\alpha) \times recency,
% \end{equation}
% where relevance measures the semantic relatedness between a record and the current context, and recency favors recently created records. The parameter $\alpha \in [0,1]$ balances the contributions of these two components.
% The top-$k$ records with the highest scores are selected for message generation or interpretation. The detailed formulations of relevance and recency for both the speaker and the listener are provided in Appendix x.
% For insights, we simply retain the insight from the most recent round. The resulting language memories, $\widetilde{\mathcal{M}}_t^{spk}=\{ \widetilde{\mathcal{D}}^{spk}, z_{k-1}^{spk} \}$ and $\widetilde{\mathcal{M}}_t^{lst}=\{ \widetilde{\mathcal{D}}^{lst}, z_{k-1}^{lst} \}$, are then provided to the speaker and listener, respectively, to support message generation and interpretation. Here, where $\widetilde{\mathcal{D}}^{spk}$ and $\widetilde{\mathcal{D}}^{lst}$ denote the sets of records retrieved by the speaker and the listener, respectively.
% We empirically demonstrate that such designs achieve performance comparable to using the full memory while substantially reducing the context length, as shown in Appendix \ref{sec:full&latest_memory}.
In this work, we adopt a simple yet intuitive strategy: during message generation and interpretation, the speaker and listener only condition on the records and the corresponding insight from the latest round, denoted as $\widetilde{\mathcal{M}}_t^{spk}=\{ \widetilde{\mathcal{D}}^{spk}, z_{k-1}^{spk} \}$ and $\widetilde{\mathcal{M}}_t^{lst}=\{ \widetilde{\mathcal{D}}^{lst}, z_{k-1}^{lst} \}$, where $\widetilde{\mathcal{D}}^x=\{ d_\tau^x| (k-1)T+1 \leq \tau \leq kT\}, x \in \{spk, lst\}$.
% Since the above language emergence process is iterative, the latest records and insight implicitly encode all preceding linguistic information.
% A proof of this property is provided in the Appendix. 
% The pseudo-code for the above process is provided in Appendix \ref{sec:algorithm}.
In Appendix \ref{sec:retrieval_variant}, we analyze the impact of different memory retrieval strategies on language emergence performance. Our results show that retrieving only the memory from the most recent round yields the best performance. Accordingly, we adopt this strategy as the default memory retrieval mechanism in Dial2Lang.

% We empirically demonstrate that such designs achieve performance comparable to using the full memory while substantially reducing the context length, as shown in Appendix \ref{sec:full&latest_memory}.

\noindent
\textbf{Summary}.
Dial2Lang adopts a reflection-like design by iteratively distilling dialogue into role-specific insights and conditioning on recent-round memory to refine language and reach shared conventions.
Nevertheless, unlike Reflexion \citep{shinn2023reflexion}, Dial2Lang targets multi-agent language emergence with asymmetric reflection, rather than improving individual reasoning trajectorie.
Although Dial2Lang does not rely on parameter updates, language still emerges through repeated interactions grounded in linguistic memory. As agents accumulate dialogues and distilled insights, they begin to reuse effective message patterns. This process induces a stable, structured language form shaped not by explicit optimization, but by memory-guided adaptation. The pseudo-code for the above process is provided in Appendix \ref{sec:algorithm}.
% Note that the language emergence process described above is iterative. The most recent insights, along with the corresponding $T$ experiences, already encapsulates all prior information. A proof of this is provided in the appendix. Thus, the context for the speaker and listener can be simplified to $\mathcal{C}_t^{spk}=\{ \widetilde{\mathcal{D}}, z_k^{spk} \}$ and $\mathcal{C}_t^{lst}=\{ \widetilde{\mathcal{D}}, z_k^{lst} \}$, where $\widetilde{\mathcal{D}}=\{ d_\tau| (k-1)T+1 \leq \tau \leq kT\}$.
% speaker's message generation can be simplified to $m_t=\pi_{\theta}(o_t, E, h_t^s)$, and the listener's selection can be simplified to $\hat{o}_t=\pi_{\phi}(m_t, S_t, E_t, h_t^s)$. 
% In Appendix X, we demonstrate that there is virtually no performance difference between these two approaches, with the latter significantly reducing the context length. Therefore, we adopt the solution that only includes the most recent dialogue memory and insights as the default.

\subsection{Leveraging Linguistic Knowledge for Zero-Shot Language Transfer}
\label{sec:transfer_variant_description}

Since linguistic knowledge is embedded in memory, a learned language can be rapidly transferred to new agents who did not participate in the original interaction via memory sharing.
As illustrated in Fig. \ref{fig:overview} (b), instead of relearning a language from scratch, the new agents are provided with the transferable linguistic knowledge, which is a subset of the linguistic memory extracted from the original agents. 
% Since linguistic knowledge is embedded within both experience and thoughts, it can be rapidly transferred to a new LLM for language acquisition. 
Specifically, we consider the following three transfer schemes:

\noindent
\textbf{Demonstration-only transfer (Only-$\mathcal{D}$)}: 
% The new player receives only the most recent $l$ dialogue records.
The new agent receives several demonstrations extracted from the final $l$ records in the latest round.
Each demonstration consists of a target object and its corresponding message, enabling the new agent to imitate the established language.

\noindent
\textbf{Insight-only transfer (Only-$\mathcal{I}$)}:
The new agent receives only the role-specific insight in the latest round. Leveraging this information, the new agent attempts to infer the underlying structure and encoding rules of the learned language.

\noindent
\textbf{Joint transfer ($\mathcal{D}+\mathcal{I}$)}:
The new agent receives demonstrations and role-specific insight in the latest round. This combination not only provides usage examples of the original language but also conveys high-level abstract linguistic knowledge.

Note that we do not directly provide the new agent with the raw records. Instead, we deliberately exclude feedback signals and provide only demonstrations consisting of meaning–message pairs $(o_t^{spk},m_t)$. This design reflects the fact that feedback signals are generated through first-hand interactions during the language emergence process and are therefore not interpretable by a new agent that did not participate in this process.
Leveraging this transferable linguistic knowledge, the new agents achieve zero-shot coordination without requiring further interaction or parameter updates.
This design allows language transfer to be both fast and lightweight, and enables new agents to coordinate effectively with minimal overhead.

Although the above method for constructing transferable linguistic knowledge is simple and intuitive, it may not be optimal due to the limited diversity of demonstrations. In case of such challenges, we introduce a variant that constructs the demonstration set by explicitly maximizing semantic diversity. 
However, results reported in Appendix \ref{sec:transfer_variant} show that constructing demonstrations using the most recent records is more effective. This observation is consistent with the analysis in Appendix \ref{sec:retrieval_variant}. Consequently, we adopt the aforementioned method for constructing transferable linguistic knowledge as the default in Dial2Lang.

\section{Experiments}
% We first evaluate Dial2Lang on the referential game.

\subsection{Setups}
\label{sec:setup}
\textbf{Environments}:
We evaluate Dial2Lang in two environments: (1) \textit{Referential game} \citep{yaolinking, conklin2023compositionality}, a standard testbed in linguistics and multi-agent communication research. This environment allows for a controlled analysis of language formation, compositionality, and transfer without confounding factors. (2) \textit{SwarmBench} \citep{ruan2025benchmarking}, an LLM-driven multi-agent benchmark that comprises multiple cooperative tasks. This environment enables us to evaluate the performance of Dial2Lang in more dynamic scenarios with larger agent populations.
We provide the detailed settings of these two environments in Appendix \ref{sec:setting_details}.

\textbf{Metrics}:
We evaluate the performance of Dial2Lang using the following metrics:
(1) \textit{Game score}, the most straightforward metric, measures whether the speaker and the listener can collaborate through communication to accomplish a specific task.
A higher score indicates more effective language between the speaker and listener.
(2) \textit{Topographic Similarity (Topsim)}, which evaluates how well object-level semantic similarity is preserved in the message space \citep{lazaridou2018emergence, brighton2006understanding, zion2024semantics}; higher values indicate more structured and compositional language.
(3) \textit{Homonymy} and \textit{Synonymy}, which characterize the mapping between attributes and characters at specific positions in messages \citep{conklin2023compositionality, kouwenhoven2025searching}.
Synonymy measures redundancy by counting how many distinct messages express the same meaning, while homonymy measures ambiguity by counting how many different meanings are conveyed by the same message. Lower values reflect more consistent and interpretable message–meaning mappings.

\textbf{Baselines}:
We compare Dial2Lang against the following baselines:
(1) \textit{EC-LLM} \citep{kouwenhoven2025searching}, in which the speaker and listener are provided with prior knowledge—specifically, several meaning–message pairs generated according to predefined rules—to bootstrap the emergence of an initial language. Language emergence is then guided by the accumulated records. Following the setting of \citet{kouwenhoven2025searching}, the prior knowledge consists of 10 meaning–message pairs.
(2) \textit{EC-LLM w/ insights}, which incorporates the insights proposed in this work. Comparisons with this baseline reveal the negative impact of prior knowledge on language emergence.
(3) \textit{ESC} \citep{ashery2025emergent}, which can be regarded as a variant of Dial2Lang that removes the insight-generation component. For clarity, we refer to this method as \textit{Dial2Lang w/o insight} throughout the remainder of the paper.
% \textit{Dial2Lang w/o insights}, which removes the insights from Dial2Lang. 
Comparisons with this baseline reveal the contribution of insights to EL.
% (4)\textit{Random}, also known as monkey typing \citep{korbak2020measuring, chaabouni2019anti}, where the speaker generates messages by randomly sampling each character. This baseline serves as a lower bound, allowing us to assess whether meaningful language emerges over repeated interactions.

During the language emergence process, we set the total number of rounds to 5, with each round consisting of $T=10$ interactions. 
The impact of the number of rounds on language emergence performance can be found in Appendix \ref{sec:ablation_T}.
% At the end of each round, we evaluate the current speaker–listener pair by running 30 independent interaction trials and report the performance as the round-level result.
For language transfer, we set the number of demonstrations $l=10$. The impact of different values of $l$ on language transfer performance is reported in Appendix \ref{sec:ablation_l}.
After the transfer, we evaluate the performance of the new speaker and listener by running 50 interaction trials.
% The number of distractors in each interaction is set to 3.
% For language transfer, the migration context includes the most recent $l=10$ interaction histories. 
We use Qwen3-max-0923\footnote{https://qwen.ai/apiplatform}, Deepseek-V3-0324\footnote{https://platform.deepseek.com}, and ChatGPT-5-0807\footnote{https://platform.openai.com} for experiments. We craft specific instructions for the speaker and listener, which can be found in Appendix \ref{sec:prompts}.
All experiments are repeated 10 times, and the averaged results are reported.

\subsection{Main Results and Findings in the Referential Game}
\label{sec:results_findings}
% \begin{figure*}
%     \centering
%     \includegraphics[width=0.98\linewidth]{fig/round_evolve.pdf}
%     \caption{Performance on Qwen3-max across rounds. As the number of rounds increases, a meaningful and structured language gradually emerges. More results can be found in Appendix \ref{sec:ec_Deepseek&gpt}.}
%     \label{fig:performance_over_round}
% \end{figure*}
For the referential game, we consider another common baseline: \textit{random}, also known as monkey typing \citep{korbak2020measuring, chaabouni2019anti}, where the speaker generates messages by randomly sampling each character. This baseline serves as a lower bound, allowing us to assess whether meaningful language emerges over repeated interactions.
The findings in the referential game are summarized as follows:

\begin{figure}[htp!]
\vspace{-0.5em}
    \begin{minipage}{1\textwidth}
        \centering
        \subfigure{
            \centering
            \includegraphics[width=0.98\textwidth]{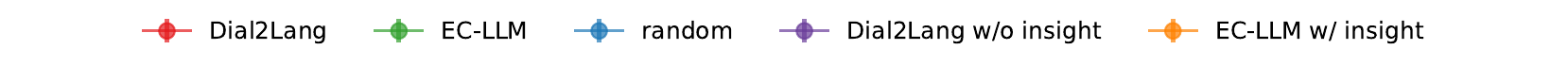}}
    \end{minipage}
    \vspace{-2em}
    
    \setcounter{subfigure}{0}
    
    \begin{minipage}{1\linewidth}
	\centering
    	\subfigure[Score ($\uparrow$)]{
    		\begin{minipage}[b]{0.23\textwidth}
    		\centering
       	 	\includegraphics[width=1\textwidth]{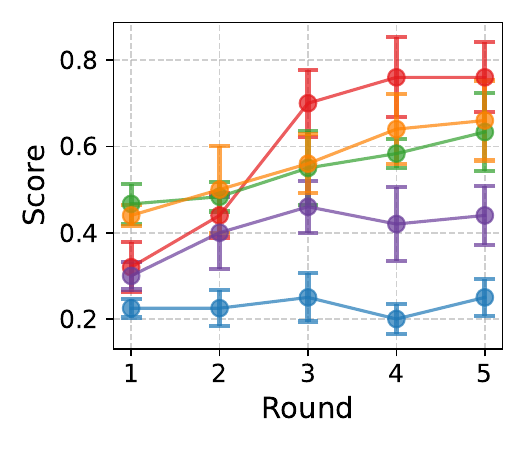}
    		\end{minipage}
    		\label{fig:performance_over_round_success}
    	}
    	\subfigure[Topsim ($\uparrow$)]{
    		\begin{minipage}[b]{0.23\textwidth}
    		\centering
   		 	\includegraphics[width=1\textwidth]{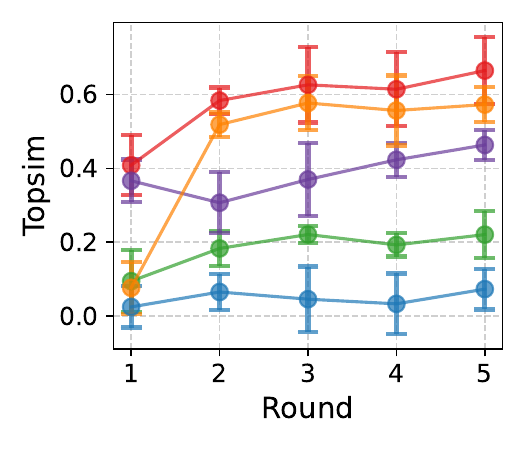}
    		\end{minipage}
    		\label{fig:performance_over_round_topsim}
    	}
        \subfigure[Homonymy ($\downarrow$)]{
    		\begin{minipage}[b]{0.23\textwidth}
    		\centering
   		 	\includegraphics[width=1\textwidth]{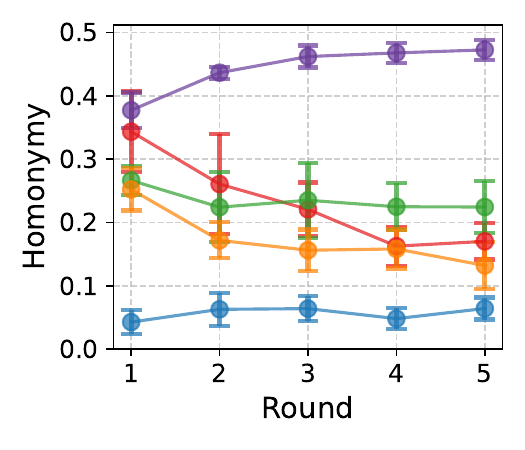}
    		\end{minipage}
    		\label{fig:performance_over_round_homonymy}
    	}
        \subfigure[Synonymy ($\downarrow$)]{
    		\begin{minipage}[b]{0.23\textwidth}
    		\centering
   		 	\includegraphics[width=1\textwidth]{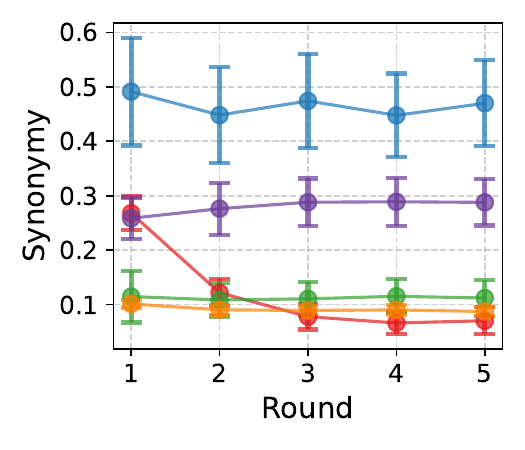}
    		\end{minipage}
    		\label{fig:performance_over_round_synonymy}
    	}
    \end{minipage}
    \vspace{-1em}
	\caption{Language emergence performance on Qwen3-max. 
    % As the number of rounds increases, a meaningful and structured language gradually emerges. 
    Arrows indicate favorable trends: $\uparrow$ denotes higher is better, $\downarrow$ denotes lower is better. More results can be found in Appendix \ref{sec:ec_Deepseek&gpt}.}
    \label{fig:performance_over_round}
    \vspace{-0.5em}
\end{figure}
\noindent

\textbf{Meaningful and structured language emerges through accumulated interactions.}
% Fig. \ref{fig:performance_over_round} shows the performance during the language emergence process. 
% Both the speaker and the listener are powered by Qwen3-max.
% Results for other LLMs are provided in Appendix \ref{sec:ec_Deepseek&gpt}.
Fig. \ref{fig:performance_over_round} shows performance in language emergence, with both the speaker and listener powered by Qwen3-max.
We find that: 
\textit{(i)} 
Dial2Lang develops an EL that outperforms the baselines. As shown in Fig. \ref{fig:performance_over_round_success}, the score steadily increases over rounds, achieving at least a 16\% improvement by the fifth round.
% Dial2Lang can develop a language has better performance than the baselines.
% % that effectively solves the referential task. 
% As shown in Fig. \ref{fig:performance_over_round_success}, the success rate steadily increases with the number of rounds. By the fifth round, Dial2Lang outperforms the baselines by at least by 16\%.
\textit{(ii)} Dial2Lang gradually develops a language that is both compositional and consistent. As shown in Fig. \ref{fig:performance_over_round_topsim}–\ref{fig:performance_over_round_synonymy}, it achieves the best performance in Topsim and synonymy, while homonymy also shows a clear downward trend.
Although Dial2Lang does not achieve the lowest homonymy, it is sufficiently low and has little impact on overall performance. 
Overall, Dial2Lang outperforms the baselines.
% Although Dial2Lang does not outperform the baselines in homonymy—likely due to the trade-off between minimizing ambiguity and maintaining compositionality—overall, these results indicate that Dial2Lang produces a highly structured and interpretable emergent language.
% a clear upward trend in the Topsim metric, while homonymy and synonymy exhibit noticeable declines.
% These observations indicate a gradual shift from holistic signals to more compositional encodings, where different segments specialize in encoding distinct attributes.
% Specifically, Dial2Lang consistently outperforms the baseline in topsim, with improvements ranging from 17\% to 810\%. 
% The random baseline yields the lowest homonymy because characters are uniformly sampled and thus do not consistently encode any semantic attribute.
More results with other LLMs are provided in Appendix \ref{sec:ec_Deepseek&gpt}, and the token consumption results are reported in Appendix \ref{sec:ec_costs}.
% Additionally, in the homonymy and synonymy metrics, our approach achieved performance comparable to the baseline after several rounds of evolution.
% Third, the two approaches show different trends in message length generation. In Fig. X, we see that the message length generated by our approach increases steadily as the number of evolution rounds grows. By the fifth round, the average message length is 21.8\% longer than in the first round. In contrast, the baseline shows little change in message length.
% We further provide several qualitative examples in Table \ref{tab:examples} in Appendix \ref{sec:examples}, demonstrating that the agent develops consistent and compositional encoding schemes that are interpretable by humans to some extend.

\begin{wrapfigure}{r}{0.5\textwidth}
\vspace{-2em}
    \begin{minipage}{1\linewidth}
        \centering
        \subfigure{
            \centering
            \includegraphics[width=0.75\textwidth]{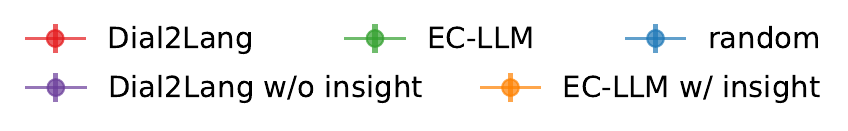}}
    \end{minipage}
    \vspace{-1em}
    
    \setcounter{subfigure}{0}
    
    \begin{minipage}{1\linewidth}
        \centering
        \subfigure{
            \centering
            \includegraphics[width=0.98\textwidth]{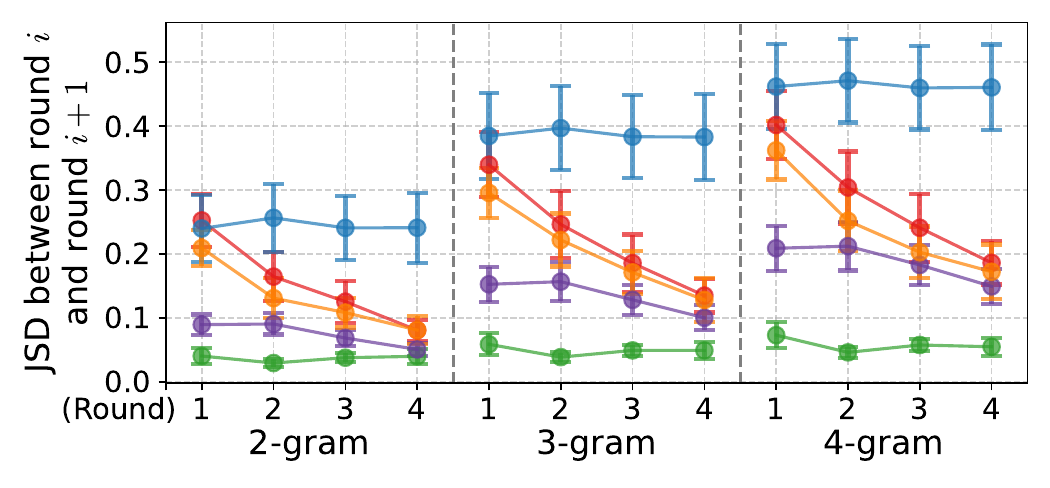}}
    \end{minipage}

    \vspace{-0.5em}
    \caption{
    % JSD between vocabulary distributions across consecutive rounds. A higher JSD in the early stage suggests that the speaker is actively exploring diverse language forms. As the number of rounds increases, the JSD decreases, indicating convergence toward a relatively stable language pattern.
    \TT{
    JSD between vocabulary distributions across consecutive rounds. Higher early-stage JSD indicates active exploration, while decreasing JSD over time reflects convergence to a relatively stable language pattern.
    }
    }
    \vspace{-0.5em}
    \label{fig:jsd_over_round}
\end{wrapfigure}

\noindent
\textbf{Prior knowledge generated by predefined rules may exert a negative impact on language emergence.}
In Fig. \ref{fig:performance_over_round_success}, we find that EC-LLM w/ insight achieves a relatively high score in the early stages. However, its performance improvements during the language emergence process are limited, and it is surpassed by Dial2Lang as early as the third round. We attribute this behavior to the prior knowledge.
% , where the initial stimuli–signal pairs provide the LLM with lexical and structural information about language. 
While these priors equip the LLM with lexical and structural information that benefits early-stage performance, they also impose constraints that restrict exploration of more flexible and diverse linguistic forms, potentially hindering long-term language evolution.
To verify this, we analyze the differences in vocabulary distribution between the old and new languages across rounds by measuring the Jensen-Shannon Divergence (JSD) \citep{lu2020diverging, altmann2017generalized, menendez1997jensen} between the n-grams of the two languages, as shown in Fig. \ref{fig:jsd_over_round}. 
A higher JSD indicates greater linguistic divergence between consecutive rounds, suggesting that the speaker is actively exploring diverse language forms. We observe that incorporating prior knowledge leads to a lower JSD in the early stage (Dial2Lang vs. EC-LLM w/ insight, Dial2Lang w/o insight vs. EC-LLM), implying insufficient exploration of alternative linguistic forms and consequently convergence to a suboptimal language strategy.

\begin{table}
    \centering
    \caption{Impact of removing insights on performance. SR denotes speaker reflection, and LS denotes listener summarization.}
    \label{tab:ablation}

    \scalebox{0.85}{
    \begin{tabular}{ccccc}
    \hline 
        Scheme  &Score
        ($\uparrow$)    
        &Topsim
        ($\uparrow$)    
        &Homonymy
        ($\downarrow$)       
        &Synonymy
        ($\downarrow$)   
        \\
        \hline
        
        w/o SR    &$0.48_{\pm 0.07}$   &$0.51_{\pm 0.06}$   &$0.43_{\pm 0.06}$   &$0.21_{\pm 0.05}$   \\
        w/o LS    &$0.63_{\pm 0.09}$   &$0.62_{\pm 0.10}$   &$0.21_{\pm 0.02}$   &$0.11_{\pm 0.02}$   \\
        
        w/o SR\&LS &$0.44_{\pm 0.07}$   &$0.46_{\pm 0.04}$   &$0.47_{\pm 0.02}$   &$0.29_{\pm 0.04}$   \\
        \hline
        Dial2Lang    &$0.76_{\pm 0.08}$   &$0.66_{\pm 0.09}$   &$0.17_{\pm 0.03}$   &$0.08_{\pm 0.03}$   \\
        \hline
          
    \end{tabular}
    }
    \vspace{-2em}
\end{table}

\noindent
\textbf{Insights play a crucial role in facilitating language emergence.}
From Fig. \ref{fig:performance_over_round}, we also observe that Dial2Lang without insights performs markedly worse than Dial2Lang. 
% Dial2Lang w/o insights removes the insights from Dial2Lang.
Notably, on the homonymy and synonymy metrics, Dial2Lang w/o insights even exhibits an apparent increase rather than a decrease.
Moreover, as shown in Fig. \ref{fig:jsd_over_round}, introducing insights substantially encourages the speaker to explore diverse language forms in the early stage, as reflected by the higher JSD values.
These findings highlight the critical role of insights in facilitating language emergence, as they provide information such as error analysis and character–meaning alignment that steers language toward greater effectiveness.
We further conduct ablation studies to investigate the impact of insights generated by the speaker and the listener on language emergence, as shown in Table \ref{tab:ablation}. 
We find that introducing reflections on the speaker side or summarizations on the listener side consistently improves performance. Importantly, the contributions of reflection and summarization are asymmetric. Removing summarization results in a 13\% drop in score, whereas removing reflection leads to a substantially larger decrease of 28\%. 
This asymmetry indicates that the speaker and listener play unequal roles in the language emergence process, with the speaker assuming a dominant role, and its language generation capability serving as the primary driving force behind language emergence.

\begin{figure}[htp!]
\vspace{-1.5em}
    \begin{minipage}{0.475\textwidth}
    
        \centering
        % \hspace{-1em}
        	\subfigure[Score ($\uparrow$)]{
        		\begin{minipage}[b]{0.475\textwidth}
        		\centering
           	 	\includegraphics[width=1.07\textwidth]{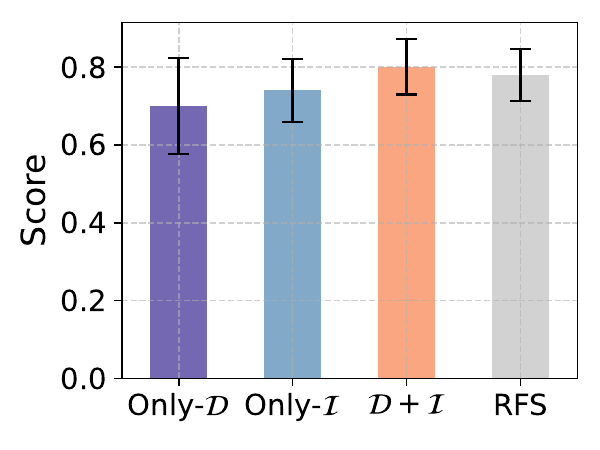}
        		\end{minipage}
        		\label{fig:env1}
        	}
            \hspace{-0.7em}
        	\subfigure[Topsim ($\uparrow$)]{
        		\begin{minipage}[b]{0.475\textwidth}
        		\centering
       		 	\includegraphics[width=1.07\textwidth]{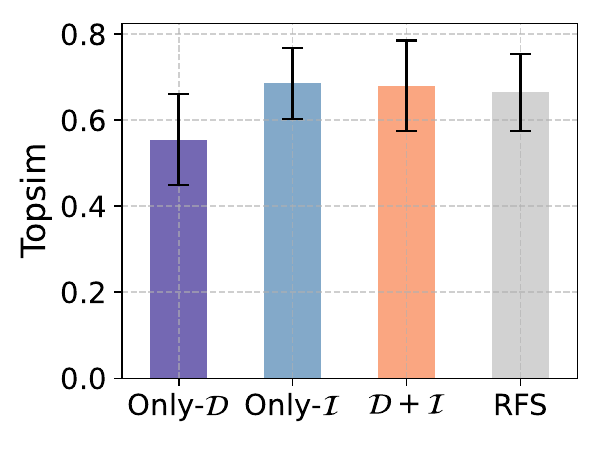}
        		\end{minipage}
        		\label{fig:env2}
        	}
         %    \subfigure[homonymy]{
        	% 	\begin{minipage}[b]{0.2\textwidth}
        	% 	\centering
       		%  	\includegraphics[width=1\textwidth]{fig/transfer_same_model_Homonomy.pdf}
        	% 	\end{minipage}
        	% 	\label{fig:env2}
        	% }
         %    \subfigure[synonymy]{
        	% 	\begin{minipage}[b]{0.2\textwidth}
        	% 	\centering
       		%  	\includegraphics[width=1\textwidth]{fig/transfer_same_model_Synonymy.pdf}
        	% 	\end{minipage}
        	% 	\label{fig:env2}
        	% }
        \vspace{-1em}
    	\caption{Performance of transferring a learned language to a high-capacity model. We report results on Qwen3-max$\rightarrow$Qwen3-max. More results are shown in Table \ref{tab:cross_transfer_large} at Appendix \ref{sec:appendix_cross_transfer_large}.}
        \label{fig:language_transfer_large_model}
        \vspace{-0.5em}
    \end{minipage}
    \hspace{1em}
    \begin{minipage}{0.475\textwidth}
            \centering
        	\subfigure[Score ($\uparrow$)]{
        		\begin{minipage}[b]{0.475\textwidth}
        		\centering
           	 	\includegraphics[width=1.07\textwidth]{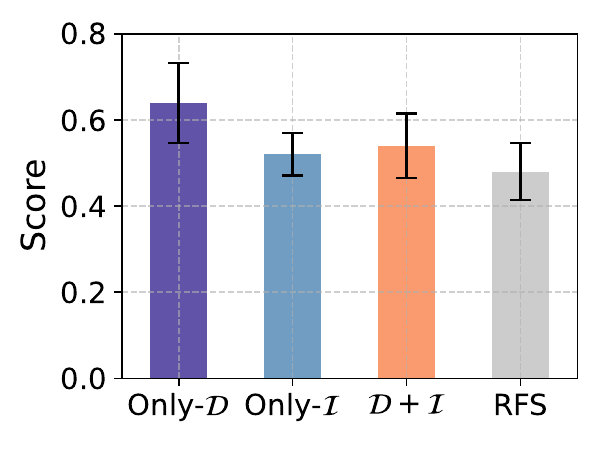}
        		\end{minipage}
        		\label{fig:env1}
        	}
            \hspace{-0.7em}
        	\subfigure[Topsim ($\uparrow$)]{
        		\begin{minipage}[b]{0.475\textwidth}
        		\centering
       		 	\includegraphics[width=1.07\textwidth]{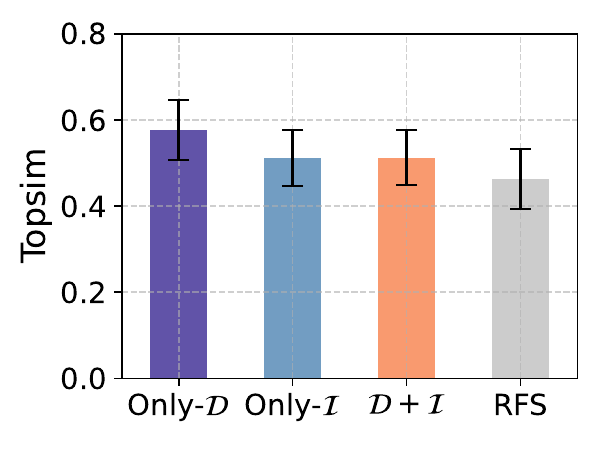}
        		\end{minipage}
        		\label{fig:env2}
        	}
         %    \subfigure[perplexity]{
        	% 	\begin{minipage}[b]{0.2\textwidth}
        	% 	\centering
       		%  	\includegraphics[width=1\textwidth]{fig/transfer_perplexity.pdf}
        	% 	\end{minipage}
        	% 	\label{fig:env2}
        	% }
         %    \subfigure[homonymy]{
        	% 	\begin{minipage}[b]{0.2\textwidth}
        	% 	\centering
       		%  	\includegraphics[width=1\textwidth]{fig/transfer_Homonomy.pdf}
        	% 	\end{minipage}
        	% 	\label{fig:env2}
        	% }
         %    \subfigure[synonymy]{
        	% 	\begin{minipage}[b]{0.2\textwidth}
        	% 	\centering
       		%  	\includegraphics[width=1\textwidth]{fig/transfer_Synonymy.pdf}
        	% 	\end{minipage}
        	% 	\label{fig:env2}
        	% }
        \vspace{-1em}
    	\caption{Performance of transferring a learned language to a smaller model. We report results on Qwen3-max$\rightarrow$Qwen2.5:14b. More results are shown in Table \ref{tab:cross_transfer_small} at Appendix \ref{sec:appendix_cross_transfer_large}.}
        \label{fig:language_transfer_small_model}
        \vspace{-0.5em}
    \end{minipage}
\end{figure}

\noindent
\textbf{Different target model capacities require different language transfer schemes. }
Fig. \ref{fig:language_transfer_large_model} and Fig. \ref{fig:language_transfer_small_model} jointly show that the optimal transfer strategy depends on the capability of the model receiving the learned language\footnote{In the following language transfer experiments, we use $x \rightarrow y$ to denote a setting where both the original speaker and listener that possess the learned language are powered by model $x$, while both new speaker and listener are powered by model $y$.}. When the learned language is transferred to a high-capacity model, as in Qwen3-max $\rightarrow$ Qwen3-max, the joint transfer scheme $\mathcal{D}+\mathcal{I}$ achieves the best performance, reaching results comparable to relearning from scratch (denoted as RFS in the following figures and tables), while Only-$\mathcal{D}$ performs the worst. This indicates that high-capacity models can effectively combine concrete demonstrations with abstract linguistic insights to recover both the usage patterns and the underlying compositional structure of the EL. In contrast, when the target model has limited capacity, as in Qwen3-max $\rightarrow$ Qwen2.5:14b, Only-$\mathcal{D}$ becomes the most effective scheme, outperforming Only-$\mathcal{I}$ and $\mathcal{D}+\mathcal{I}$ by 23\% and 19\% in score, and by 13\% and 12\% in Topsim, respectively. This suggests that smaller models struggle to interpret the high-level abstractions encoded in insights, whereas demonstrations provide direct meaning–message pairs that can be more easily exploited through imitation and pattern matching. Overall, these results demonstrate that language transfer should be adapted to the capacity of the target model: stronger models benefit from combining examples with distilled linguistic rules, while weaker models rely more effectively on concrete demonstrations.

\begin{table}[h!]
    \centering
    \begin{minipage}[t]{0.65\textwidth}
        \centering
        \caption{Score ($\uparrow$) when introducing a new agent into the original community. New Spk. and New Lst. denote conditions in which one new speaker or listener is added to the original community, respectively. We report results on Qwen3-max$\rightarrow$Qwen3-max.}
        % \vspace{-0.5em}
        \scalebox{0.8}{
        \begin{tabular}{ccccc}
        \hline 
            Role&Only-$\mathcal{D}$    &Only-$\mathcal{I}$    &$\mathcal{D}+\mathcal{I}$       &\makecell[c]{RFS}\\
            % relearning\\from scratch}   \\
            \hline
            
            \makecell{New Spk.}    &$0.68_{\pm 0.08}$   &$0.73_{\pm 0.11}$   &$0.78_{\pm 0.06}$      &$0.31_{\pm 0.08}$   \\
    
            \makecell{New Lst.}    &$0.71_{\pm 0.07}$   &$0.72_{\pm 0.08}$   &$0.76_{\pm 0.08}$      &$0.36_{\pm 0.09}$   \\
            \hline
              
        \end{tabular}
        }
        \label{tab:transfer_different_community}
    \end{minipage}
    \hspace{0.5em}
    \begin{minipage}[t]{0.30\textwidth}
        \centering
        \caption{Token consumption ($\downarrow$) under different schemes. We report results on Qwen3-max$\rightarrow$Qwen3-max.}
        % \vspace{-0.5em}
        \scalebox{0.725}{
        \begin{tabular}{cccc}
        % \centering
        \hline 
            Only-$\mathcal{D}$    &Only-$\mathcal{I}$    &$\mathcal{D}+\mathcal{I}$       &\makecell[c]{RFS}  \\
            \hline
            
            $312$   &$2174$   &$2335$      &$103276$   \\
            \hline
              
        \end{tabular}
        }
        \label{tab:transfer_token_cost}
    \end{minipage}
    
    % \vspace{-1em}
\end{table}

\noindent
\textbf{Language transfer is crucial for enabling scalable multi-agent collaboration and is more efficient than relearning a language from scratch.} 
In earlier experiments, we examined language transfer by migrating a language learned by one speaker–listener pair to another. This setting assumes two fully isolated communities, where the new agents do not interact with the original ones.
We therefore consider a more realistic scenario in which a new agent joins an existing community \citep{graesser2019emergent, cope2024learning}.
% to collaborate with agents—a classical setting discussed in prior work (see X). 
As shown in Table \ref{tab:transfer_different_community}, relearning from scratch leads to severe performance degradation, indicating that the languages formed by the two communities are mutually unintelligible, consistent with findings reported in \citet{bullard2021quasi, cope2024learning}. In contrast, all language transfer schemes exhibit stable performance, confirming the effectiveness of language transfer compared to relearning from scratch.
We also report the token consumption required for a new agent to acquire a language in Table \ref{tab:transfer_token_cost}. All language transfer strategies require significantly fewer tokens than relearning from scratch, with Only-$\mathcal{D}$ being the most efficient, consuming approximately 0.3\% of the tokens required by relearning from scratch.
In addition, the encoding and structural forms of the languages remain highly consistent after transfer (see Appendix \ref{sec:change_after_transfer}).
Taken together, these findings indicate that language transfer serves as a form of knowledge reuse that bypasses redundant relearning and enables scalable cooperative behavior among agents.

\subsection{Main Results and Findings in SwarmBench}

SwarmBench \citep{ruan2025benchmarking} is more challenging than the referential game due to its larger state space and more complex multi-agent interactions, yet we observe consistent findings. Specifically, meaningful language emerges through repeated interactions, with substantial improvements driven by linguistic insights. Furthermore, insight-driven language transfer achieves better performance and enables scalable coordination. In addition, we observe several interesting phenomena, as summarized below. We provide the detailed environment settings of SwarmBench in Appendix \ref{sec:swarmbench_setting}.

% \subsection{Results}
% Beyond the referential game experiments, we further evaluate Dial2Lang on SwarmBench \citep{ruan2025benchmarking}, an LLM-driven multi-agent collaboration benchmark, to assess its effectiveness in more dynamic settings with larger agent populations. Detailed environment descriptions and configurations are provided in Appendix \ref{sec:swarmbench_setting}. We implement Dial2Lang by modifying the original prompting in SwarmBench, as illustrated in Appendix \ref{sec:prompts}. All experiments are repeated 10 times.

\begin{figure}[htbp]
    \vspace{-1em}
    \centering
    \subfigure[(Left) Language emergence performance of Dial2Lang across multiple SwarmBench tasks. (Right) Language emergence performance of Dial2Lang with different LLMs on the Flocking task. We set the number of agents to 10.]{
        \begin{minipage}{0.65\textwidth}
            \includegraphics[width=1.0\linewidth]{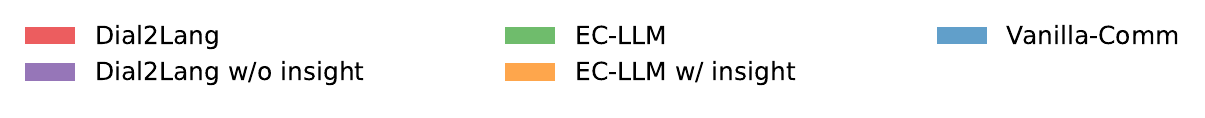}
            \vspace{-1.75em}

            \begin{minipage}{0.505\textwidth}
                \includegraphics[width=1\linewidth]{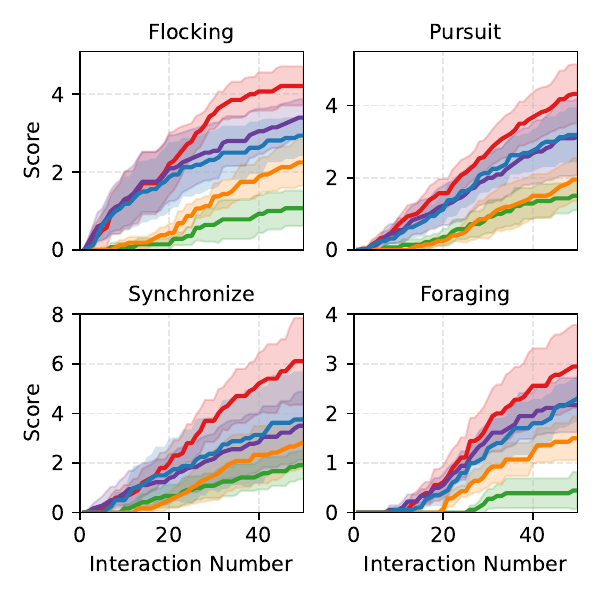}
            \end{minipage}
            \begin{minipage}{0.455\textwidth}
                \includegraphics[width=1\linewidth]{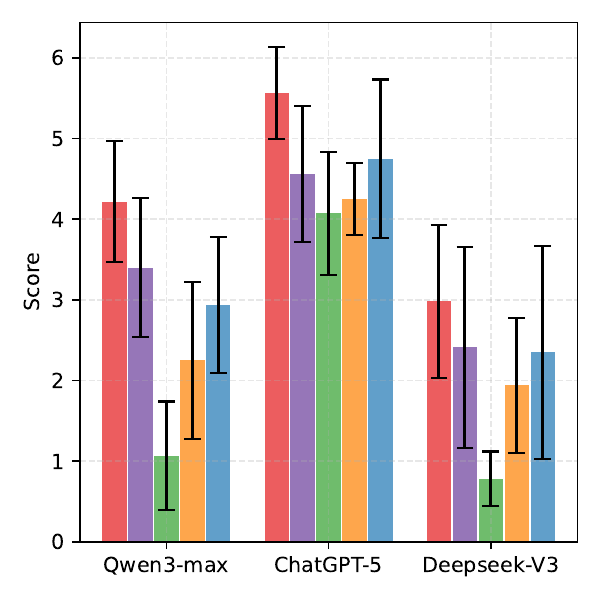}
            \end{minipage}
        \end{minipage}
        \label{fig:swarmbench_res_emergent}
    }
    \hspace{1em}
    \subfigure[Performance of different language transfer strategies as the number of newly introduced agents varies.]{
        \begin{minipage}{0.28\linewidth}
            \centering
            \vspace{0.25em}
            % \includegraphics[width=1\linewidth]{fig/swarmbench_variant_model.pdf}
            % \vspace{0.25em} % 两张图之间的间距
            \includegraphics[width=1.05\linewidth]{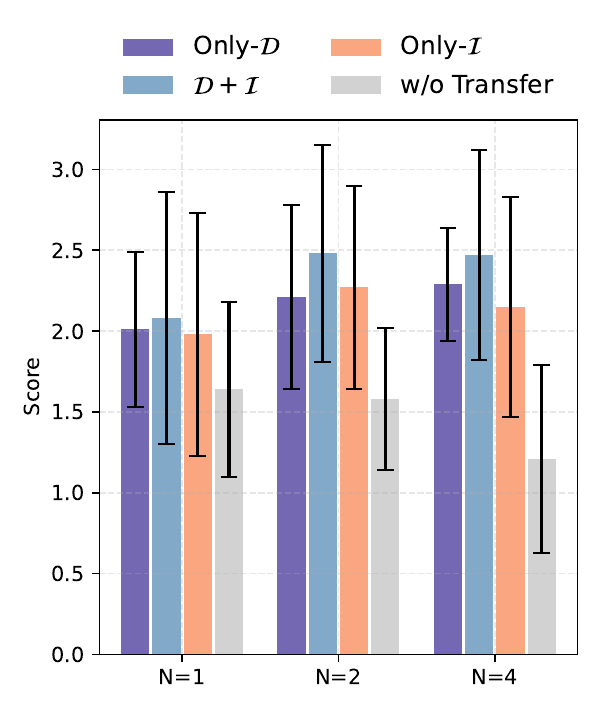}
        \end{minipage}
        \label{fig:swarmbench_res_transfer}
    }
    \vspace{-0.5em}
    \caption{Dial2Lang performance on SwarmBench. We report the results on Qwen3-max.}
    \vspace{-0.5em}
    \label{fig:swarmbench_res}
\end{figure}

\textbf{Benefits of linguistic insights increase with task complexity}.
% SwarmBench is more complex than the Referential Game, requiring more interaction rounds for agents to learn effectively, shown in Fig. \ref{fig:swarmbench_res_emergent} (left).
% For language emergence, we initialize 10 agents within the SwarmBench environment. 
% Each agent simultaneously acts as both speaker and listener.
% The total number of rounds is set to 5, with each round consisting of 10 interaction steps.
Fig. \ref{fig:swarmbench_res_emergent} presents the performance of Dial2Lang across multiple SwarmBench tasks.
Here, we consider a new baseline, namely the native communication scheme of SwarmBench, in which agent generates messages solely based on their current observations. 
This can be regarded as a variant of Dial2Lang w/o insight where $\widetilde{\mathcal{D}}^{spk}=\widetilde{\mathcal{D}}^{lst}=\emptyset$, a formulation that is widely observed in existing multi-agent collaboration approaches \citep{park2023generative, taniguchi2024generative}.
We call this scheme Vanilla-Comm.
% We observe that by approximately the 20th interaction—after agents have generated insights twice—Dial2Lang consistently achieves substantial improvements over baselines, with score gains ranging from 23.8\% to 293.8\%. 
We observe that after approximately 20 interactions—corresponding to two rounds of insight generation—Dial2Lang achieves substantial performance improvements over other methods, with score gains ranging from 23.8\% to 293.8\%. Notably, both EC-LLM and EC-LLM w/ insight exhibit severe performance degradation. This finding suggests that, in the SwarmBench environment that is more dynamic than the referential game, introducing rule-based prior linguistic knowledge can adversely affect performance.
Furthermore, Dial2Lang w/o insight performs comparably to Vanilla-Comm, indicating that simply providing agents with historical dialogue records does not yield meaningful performance gains. This observation further highlights the critical role of the insight mechanism in enabling effective language emergence in Dial2Lang.
% Notably, Dial2Lang w/o. insight performs similarly to the baseline, further highlighting the critical role of insight formation in facilitating language emergence.
Using the Flocking task as a case study, we further evaluate Dial2Lang under different LLMs, as shown in Fig. \ref{fig:swarmbench_res_emergent} (right).
% , we report the language emergence performance of Dial2Lang with different LLMs on the Flocking task.
Experimental results show that Dial2Lang consistently improves performance across all tested models, demonstrating its robustness to the choice of underlying LLM.
Overall, the benefits of insights are more pronounced on SwarmBench, which presents a substantially more complex setting than the referential game.

\textbf{The more new agents, the greater the gains from insight-based language transfer}.
Increasing the number of agents typically makes coordination more challenging and can degrade performance. However, we find that when agents are well-prepared through effective language transfer, adding more agents yields consistent gains—the more agents, the better.
Fig. \ref{fig:swarmbench_res_transfer} compares different language transfer strategies. Taking the Flocking task as a case study, we first allow 10 agents to interact for 50 rounds to establish an initial communication protocol. We then introduce $N$ additional agents, after which the $10 + N$ agents continue interacting for 20 rounds. We measure the performance over these 20 interaction rounds. The results show that all language transfer strategies outperform the no-transfer setting. Moreover, the performance gains increase as the number of newly introduced agents grows. These findings suggest that language transfer enables newly introduced agents to rapidly adapt to the existing communication protocol and effectively collaborate with other agents.

% \begin{figure}
%     \centering
%     \includegraphics[width=0.5\linewidth]{fig/swarmbench.pdf}
%     \caption{Caption}
%     \label{fig:placeholder}
% \end{figure}
% \begin{figure}[htbp]
%     \centering
%     \begin{minipage}{0.525\linewidth}
%         \centering
%         \includegraphics[width=1\linewidth]{fig/swarmbench.pdf}
%     \end{minipage}
%     \begin{minipage}{0.425\linewidth}
%         \centering
%         \includegraphics[width=1\linewidth]{fig/swarmbench_variant_model.pdf}
%         \vspace{0.25em} % 两张图之间的间距
        
%         \includegraphics[width=1\linewidth]{fig/swarmbench_transfer.pdf}
%     \end{minipage}
%     \caption{(Left) Language emergence performance of Dial2Lang on Qwen3-max across multiple SwarmBench tasks.
% (Top right) Language emergence performance of Dial2Lang with different LLMs on the Flocking task.
% (Bottom right) Performance of different language transfer strategies as the number of newly introduced agents varies on the Flocking task.}
%     \label{fig:swarmbench_res}
% \end{figure}

\section{Conclusion}
\label{sec:conclusion}
% In this paper, we investigate the use of LLMs for language emergence and transfer. We propose Dial2Lang, a memory-driven framework that enables language emergence and transfer without any prior knowledge of the target language. Dial2Lang maintains linguistic memory comprising multi-round interaction histories and periodically generated insights. These textual memories guide agents in developing more effective and consistent languages and enable the learned language to be rapidly transferred to new agents at minimal cost. Overall, our work lays a foundation for scalable and autonomous cooperative communication among LLM-based agents.

In this paper, we introduced Dial2Lang, a memory-driven framework for EL and cross-agent transfer in LLM-based multi-agent systems. By distilling multi-round interactions into structured linguistic insights, Dial2Lang enables agents to develop more compositional, consistent, and transferable communication protocols without parameter updates or predefined language specifications.
Our experiments demonstrate improved task performance, efficient zero-shot language transfer, and robust scalability across agents and tasks. Beyond the empirical gains, our findings highlight the importance of abstraction and role-specific linguistic memory in stabilizing language emergence. Overall, Dial2Lang provides a step toward scalable and autonomous cooperative communication among LLM-based agents.

\textbf{Limitations and Future Work.}
Although we explore language emergence and transfer with LLM-based agents and reveal several notable findings, we acknowledge that this work remains preliminary. 
First, Dial2Lang relies heavily on LLM-driven reasoning to generate high-level insights, yet these insights are produced from limited interaction data and lack external validation, which may lead to unstable or biased abstractions that affect language evolution.
Second, although our experiments show that recency-based memory retrieval performs best, our current tasks primarily depend on recent interaction history and may not fully capture the benefits of long-term memory retrieval.
Future work will extend Dial2Lang to more complex, interaction-intensive tasks requiring long-term memory, while exploring more effective and adaptive retrieval strategies.

%%%%%%%%%%%%%%%%%%%%%%%%%%%%%%%%%%%%%%%%%%%%%%%%%%%%%%%%%%%%

\bibliographystyle{unsrtnat}
\bibliography{ref}

\begin{thebibliography}{59}
\providecommand{\natexlab}[1]{#1}
\providecommand{\url}[1]{\texttt{#1}}
\expandafter\ifx\csname urlstyle\endcsname\relax
  \providecommand{\doi}[1]{doi: #1}\else
  \providecommand{\doi}{doi: \begingroup \urlstyle{rm}\Url}\fi

\bibitem[Yuan et~al.(2023)Yuan, Chung, Yuan, and Fu]{yuan2023dacom}
Tingting Yuan, Hwei-Ming Chung, Jie Yuan, and Xiaoming Fu.
\newblock Dacom: Learning delay-aware communication for multi-agent
  reinforcement learning.
\newblock In \emph{Proceedings of the AAAI Conference on Artificial
  Intelligence}, pages 11763--11771, 2023.

\bibitem[Li et~al.(2022)Li, Tang, Yang, Hao, Sang, Zheng, Hao, Taylor, Tao, and
  Wang]{li2022pmic}
Pengyi Li, Hongyao Tang, Tianpei Yang, Xiaotian Hao, Tong Sang, Yan Zheng,
  Jianye Hao, Matthew~E Taylor, Wenyuan Tao, and Zhen Wang.
\newblock Pmic: Improving multi-agent reinforcement learning with progressive
  mutual information collaboration.
\newblock In \emph{Proceedings of the International Conference on Machine
  Learning}, pages 12979--12997, 2022.

\bibitem[Lo et~al.(2024)Lo, Sengupta, Foerster, and
  Noukhovitch]{lo2024learning}
Yat~Long Lo, Biswa Sengupta, Jakob~Nicolaus Foerster, and Michael Noukhovitch.
\newblock Learning multi-agent communication with contrastive learning.
\newblock In \emph{Proceedings of the International Conference on Learning
  Representations}, pages 12528--12545, 2024.

\bibitem[Hu et~al.(2024)Hu, Shen, Zhang, and Tao]{hulearning}
Shengchao Hu, Li~Shen, Ya~Zhang, and Dacheng Tao.
\newblock Learning multi-agent communication from graph modeling perspective.
\newblock In \emph{Proceedings of the International Conference on Learning
  Representations}, pages 20469--20484, 2024.

\bibitem[Chaabouni et~al.(2020)Chaabouni, Kharitonov, Bouchacourt, Dupoux, and
  Baroni]{chaabouni2020compositionality}
Rahma Chaabouni, Eugene Kharitonov, Diane Bouchacourt, Emmanuel Dupoux, and
  Marco Baroni.
\newblock Compositionality and generalization in emergent languages.
\newblock In \emph{Proceedings of the 58th Annual Meeting of the Association
  for Computational Linguistics}, pages 4427--4442, 2020.

\bibitem[Auersperger and Pecina(2022)]{auersperger2022defending}
Michal Auersperger and Pavel Pecina.
\newblock Defending compositionality in emergent languages.
\newblock In \emph{Proceedings of the 2022 Conference of the North American
  chapter of the association for computational linguistics: Human language
  technologies: Student research workshop}, pages 285--291, 2022.

\bibitem[Yao et~al.(2022)Yao, Yu, Zhang, Narasimhan, Tenenbaum, and
  Gan]{yaolinking}
Shunyu Yao, Mo~Yu, Yang Zhang, Karthik~R Narasimhan, Joshua~B Tenenbaum, and
  Chuang Gan.
\newblock Linking emergent and natural languages via corpus transfer.
\newblock In \emph{Proceedings of the International Conference on Learning
  Representations}, pages 20887--20904, 2022.

\bibitem[Li et~al.(2020)Li, Ponti, Vuli{\'c}, and Korhonen]{li2020emergent}
Yaoyiran Li, Edoardo~Maria Ponti, Ivan Vuli{\'c}, and Anna Korhonen.
\newblock Emergent communication pretraining for few-shot machine translation.
\newblock In \emph{Proceedings of the 28th International Conference on
  Computational Linguistics}, pages 4716--4731, 2020.

\bibitem[Papadimitriou and Jurafsky(2020)]{papadimitriou2020learning}
Isabel Papadimitriou and Dan Jurafsky.
\newblock Learning music helps you read: Using transfer to study linguistic
  structure in language models.
\newblock In \emph{Proceedings of the 2020 Conference on Empirical Methods in
  Natural Language Processing (EMNLP)}, pages 6829--6839, 2020.

\bibitem[Peters et~al.(2025)Peters, Waubert~de Puiseau, Tercan, Gopikrishnan,
  Lucas~de Carvalho, Bitter, and Meisen]{peters2025emergent}
Jannik Peters, Constantin Waubert~de Puiseau, Hasan Tercan, Arya Gopikrishnan,
  Gustavo~Adolpho Lucas~de Carvalho, Christian Bitter, and Tobias Meisen.
\newblock Emergent language: a survey and taxonomy.
\newblock \emph{Autonomous Agents and Multi-Agent Systems}, 39\penalty0
  (1):\penalty0 18, 2025.

\bibitem[Chaabouni et~al.(2022)Chaabouni, Strub, Altch{\'e}, Tarassov, Tallec,
  Davoodi, Mathewson, Tieleman, Lazaridou, and Piot]{chaabouni2021emergent}
Rahma Chaabouni, Florian Strub, Florent Altch{\'e}, Eugene Tarassov, Corentin
  Tallec, Elnaz Davoodi, Kory~Wallace Mathewson, Olivier Tieleman, Angeliki
  Lazaridou, and Bilal Piot.
\newblock Emergent communication at scale.
\newblock In \emph{Proceedings of the International conference on learning
  representations}, pages 3184--3213, 2022.

\bibitem[Bullard et~al.(2021)Bullard, Kiela, Meier, Pineau, and
  Foerster]{bullard2021quasi}
Kalesha Bullard, Douwe Kiela, Franziska Meier, Joelle Pineau, and Jakob
  Foerster.
\newblock Quasi-equivalence discovery for zero-shot emergent communication.
\newblock \emph{arXiv preprint arXiv:2103.08067}, 2021.

\bibitem[Graesser et~al.(2019)Graesser, Cho, and Kiela]{graesser2019emergent}
Laura~Harding Graesser, Kyunghyun Cho, and Douwe Kiela.
\newblock Emergent linguistic phenomena in multi-agent communication games.
\newblock In \emph{Proceedings of the 2019 conference on empirical methods in
  natural language processing and the 9th international joint conference on
  natural language processing (EMNLP-IJCNLP)}, pages 3700--3710, 2019.

\bibitem[Cope and McBurney(2024)]{cope2024learning}
Dylan Cope and Peter McBurney.
\newblock Learning translations: emergent communication pretraining for
  cooperative language acquisition.
\newblock In \emph{Proceedings of the International Joint Conference on
  Artificial Intelligence}, pages 40--48, 2024.

\bibitem[Galke et~al.(2023)Galke, Ram, and Raviv]{galke2023makes}
Lukas Galke, Yoav Ram, and Limor Raviv.
\newblock What makes a language easy to deep-learn? deep neural networks and
  humans similarly benefit from compositional structure.
\newblock \emph{arXiv preprint arXiv:2302.12239}, 2023.

\bibitem[Sarkar et~al.(2025)Sarkar, Xia, Liu, and Sadigh]{sarkar2025training}
Bidipta Sarkar, Warren Xia, C~Karen Liu, and Dorsa Sadigh.
\newblock Training language models for social deduction with multi-agent
  reinforcement learning.
\newblock In \emph{Proceedings of the 24th International Conference on
  Autonomous Agents and Multiagent Systems}, pages 1830--1839, 2025.

\bibitem[Ueda et~al.(2025)Ueda, Hirota, Takahashi, Omi, Arima, and
  Ishigaki]{ueda2025exploring}
Keisuke Ueda, Wataru Hirota, Kosuke Takahashi, Takahiro Omi, Kosuke Arima, and
  Tatsuya Ishigaki.
\newblock Exploring the design of multi-agent llm dialogues for research
  ideation.
\newblock In \emph{Proceedings of the 26th Annual Meeting of the Special
  Interest Group on Discourse and Dialogue}, pages 322--337, 2025.

\bibitem[Zhang et~al.(2024)Zhang, Dong, Zhang, Payne, and
  Zhang]{zhang2024large}
Shiyao Zhang, Yuji Dong, Yichuan Zhang, Terry~R Payne, and Jie Zhang.
\newblock Large language model assissted multi-agent dialogue for ontology
  alignment.
\newblock In \emph{Proceedings of the 23rd International Conference on
  Autonomous Agents and Multiagent Systems}, pages 2594--2596, 2024.

\bibitem[Kouwenhoven et~al.(2025{\natexlab{a}})Kouwenhoven, Peeperkorn, and
  Verhoef]{kouwenhoven2025searching}
Tom Kouwenhoven, Max Peeperkorn, and Tessa Verhoef.
\newblock Searching for structure: Investigating emergent communication with
  large language models.
\newblock In \emph{Proceedings of the 31st International Conference on
  Computational Linguistics}, pages 9977--9991, 2025{\natexlab{a}}.

\bibitem[Kouwenhoven et~al.(2025{\natexlab{b}})Kouwenhoven, Peeperkorn,
  de~Kleijn, and Verhoef]{kouwenhoven2025shaping}
Tom Kouwenhoven, Max Peeperkorn, Roy de~Kleijn, and Tessa Verhoef.
\newblock Shaping shared languages: Human and large language models' inductive
  biases in emergent communication.
\newblock In \emph{Proceedings of the International Joint Conference on
  Artificial Intelligence}, pages 10298--10306, 2025{\natexlab{b}}.

\bibitem[Ashery et~al.(2025)Ashery, Aiello, and
  Baronchelli]{ashery2025emergent}
Ariel~Flint Ashery, Luca~Maria Aiello, and Andrea Baronchelli.
\newblock Emergent social conventions and collective bias in llm populations.
\newblock \emph{Science Advances}, 11\penalty0 (20):\penalty0 eadu9368, 2025.

\bibitem[Mu and Goodman(2021)]{mu2021emergent}
Jesse Mu and Noah Goodman.
\newblock Emergent communication of generalizations.
\newblock In \emph{Proceedings of the 35th International Conference on Neural
  Information Processing Systems}, pages 17994--18007, 2021.

\bibitem[Kobrock et~al.(2025)Kobrock, Ohmer, Bruni, and
  Gotzner]{kobrock2025agents}
Kristina Kobrock, Xenia Ohmer, Elia Bruni, and Nicole Gotzner.
\newblock Agents generalize to novel levels of abstraction by using adaptive
  linguistic strategies.
\newblock In \emph{Findings of the Association for Computational Linguistics:
  ACL 2025}, pages 8685--8699, 2025.

\bibitem[Chaabouni et~al.(2019)Chaabouni, Kharitonov, Dupoux, and
  Baroni]{chaabouni2019anti}
Rahma Chaabouni, Eugene Kharitonov, Emmanuel Dupoux, and Marco Baroni.
\newblock Anti-efficient encoding in emergent communication.
\newblock In \emph{Proceedings of the 33rd International Conference on Neural
  Information Processing Systems}, pages 6293--6303, 2019.

\bibitem[Li et~al.(2023)Li, Zhang, Sun, Du, Wen, Wang, and
  Pan]{li2023cooperative}
Yang Li, Shao Zhang, Jichen Sun, Yali Du, Ying Wen, Xinbing Wang, and Wei Pan.
\newblock Cooperative open-ended learning framework for zero-shot coordination.
\newblock In \emph{Proceedings of the International Conference on Machine
  Learning}, pages 20470--20484, 2023.

\bibitem[Hu et~al.(2021)Hu, Lerer, Cui, Pineda, Brown, and Foerster]{hu2021off}
Hengyuan Hu, Adam Lerer, Brandon Cui, Luis Pineda, Noam Brown, and Jakob
  Foerster.
\newblock Off-belief learning.
\newblock In \emph{Proceedings of the International Conference on Machine
  Learning}, pages 4369--4379, 2021.

\bibitem[Martinez-Lopez et~al.(2025)Martinez-Lopez, Li, Lu, and
  Chen]{martinez2025context}
Fernando Martinez-Lopez, Tao Li, Yingdong Lu, and Juntao Chen.
\newblock In-context reinforcement learning via communicative world models.
\newblock \emph{arXiv preprint arXiv:2508.06659}, 2025.

\bibitem[Li and Zhang(2024)]{li2024context}
Xinran Li and Jun Zhang.
\newblock Context-aware communication for multi-agent reinforcement learning.
\newblock In \emph{Proceedings of the 23rd International Conference on
  Autonomous Agents and Multiagent Systems}, pages 1156--1164, 2024.

\bibitem[Andreas et~al.(2017)Andreas, Dragan, and
  Klein]{andreas2017translating}
Jacob Andreas, Anca Dragan, and Dan Klein.
\newblock Translating neuralese.
\newblock In \emph{Proceedings of the 55th Annual Meeting of the Association
  for Computational Linguistics (Volume 1: Long Papers)}, pages 232--242, 2017.

\bibitem[Levy et~al.(2025)Levy, Paradise, Carmeli, Meir, Goldwasser, and
  Belinkov]{levy2025unsupervised}
Ido Levy, Orr Paradise, Boaz Carmeli, Ron Meir, Shafi Goldwasser, and Yonatan
  Belinkov.
\newblock Unsupervised translation of emergent communication.
\newblock In \emph{Proceedings of the AAAI Conference on Artificial
  Intelligence}, volume~39, pages 23231--23239, 2025.

\bibitem[Shinn et~al.(2023)Shinn, Cassano, Gopinath, Narasimhan, and
  Yao]{shinn2023reflexion}
Noah Shinn, Federico Cassano, Ashwin Gopinath, Karthik Narasimhan, and Shunyu
  Yao.
\newblock Reflexion: language agents with verbal reinforcement learning.
\newblock In \emph{Proceedings of the 37th International Conference on Neural
  Information Processing Systems}, pages 8634--8652, 2023.

\bibitem[Shan et~al.(2025)Shan, Luo, Zhu, Yuan, and Wu]{shan2025cognitive}
Lianlei Shan, Shixian Luo, Zezhou Zhu, Yu~Yuan, and Yong Wu.
\newblock Cognitive memory in large language models.
\newblock \emph{arXiv preprint arXiv:2504.02441}, 2025.

\bibitem[Zhang et~al.(2025{\natexlab{a}})Zhang, Dai, Bo, Ma, Li, Chen, Zhu,
  Dong, and Wen]{zhang2025survey}
Zeyu Zhang, Quanyu Dai, Xiaohe Bo, Chen Ma, Rui Li, Xu~Chen, Jieming Zhu,
  Zhenhua Dong, and Ji-Rong Wen.
\newblock A survey on the memory mechanism of large language model-based
  agents.
\newblock \emph{ACM Transactions on Information Systems}, 43\penalty0
  (6):\penalty0 1--47, 2025{\natexlab{a}}.

\bibitem[Hu et~al.(2025)Hu, Liu, Yue, Zhang, Liu, Zhu, Lin, Guo, Dou, Xi,
  et~al.]{hu2025memory}
Yuyang Hu, Shichun Liu, Yanwei Yue, Guibin Zhang, Boyang Liu, Fangyi Zhu,
  Jiahang Lin, Honglin Guo, Shihan Dou, Zhiheng Xi, et~al.
\newblock Memory in the age of ai agents.
\newblock \emph{arXiv preprint arXiv:2512.13564}, 2025.

\bibitem[Liu et~al.(2023)Liu, Yang, Shen, Hu, Zhang, Gu, and
  Zhang]{liu2023think}
Lei Liu, Xiaoyan Yang, Yue Shen, Binbin Hu, Zhiqiang Zhang, Jinjie Gu, and
  Guannan Zhang.
\newblock Think-in-memory: Recalling and post-thinking enable llms with
  long-term memory.
\newblock \emph{arXiv preprint arXiv:2311.08719}, 2023.

\bibitem[Hu et~al.(2023)Hu, Fu, Du, Luo, Zhao, and Zhao]{hu2023chatdb}
Chenxu Hu, Jie Fu, Chenzhuang Du, Simian Luo, Junbo Zhao, and Hang Zhao.
\newblock Chatdb: Augmenting llms with databases as their symbolic memory.
\newblock \emph{arXiv preprint arXiv:2306.03901}, 2023.

\bibitem[Packer et~al.(2023)Packer, Wooders, Lin, Fang, Patil, Stoica, and
  Gonzalez]{packer2023memgpt}
Charles Packer, Sarah Wooders, Kevin Lin, Vivian Fang, Shishir~G Patil, Ion
  Stoica, and Joseph~E Gonzalez.
\newblock Memgpt: Towards llms as operating systems.
\newblock \emph{arXiv preprint arXiv:2310.08560}, 2023.

\bibitem[Xu et~al.(2025)Xu, Mao, Bai, Gu, Li, and Zhu]{xu2025everything}
Xiwei Xu, Robert Mao, Quan Bai, Xuewu Gu, Yechao Li, and Liming Zhu.
\newblock Everything is context: Agentic file system abstraction for context
  engineering.
\newblock \emph{arXiv preprint arXiv:2512.05470}, 2025.

\bibitem[Rasmussen et~al.(2025)Rasmussen, Paliychuk, Beauvais, Ryan, and
  Chalef]{rasmussen2025zep}
Preston Rasmussen, Pavlo Paliychuk, Travis Beauvais, Jack Ryan, and Daniel
  Chalef.
\newblock Zep: a temporal knowledge graph architecture for agent memory.
\newblock \emph{arXiv preprint arXiv:2501.13956}, 2025.

\bibitem[Markovic et~al.(2025)Markovic, Obradovic, Hajdu, and
  Pavlovic]{markovic2025optimizing}
Vasilije Markovic, Lazar Obradovic, Laszlo Hajdu, and Jovan Pavlovic.
\newblock Optimizing the interface between knowledge graphs and llms for
  complex reasoning.
\newblock \emph{arXiv preprint arXiv:2505.24478}, 2025.

\bibitem[Tenenbaum et~al.(2011)Tenenbaum, Kemp, Griffiths, and
  Goodman]{tenenbaum2011grow}
Joshua~B Tenenbaum, Charles Kemp, Thomas~L Griffiths, and Noah~D Goodman.
\newblock How to grow a mind: Statistics, structure, and abstraction.
\newblock \emph{science}, 331\penalty0 (6022):\penalty0 1279--1285, 2011.

\bibitem[Yu and Smith(2007)]{yu2007rapid}
Chen Yu and Linda~B Smith.
\newblock Rapid word learning under uncertainty via cross-situational
  statistics.
\newblock \emph{Psychological science}, 18\penalty0 (5):\penalty0 414--420,
  2007.

\bibitem[Wang et~al.(2025)Wang, Zhang, Zhu, Zhang, Shi, and
  Feng]{wang2025leveraging}
Chengbing Wang, Yang Zhang, Fengbin Zhu, Jizhi Zhang, Tianhao Shi, and Fuli
  Feng.
\newblock Leveraging memory retrieval to enhance llm-based generative
  recommendation.
\newblock In \emph{Companion Proceedings of the ACM on Web Conference 2025},
  pages 1346--1350, 2025.

\bibitem[Zhang et~al.(2025{\natexlab{b}})Zhang, Yuan, and
  Jiang]{zhang2025bridging}
Yujie Zhang, Weikang Yuan, and Zhuoren Jiang.
\newblock Bridging intuitive associations and deliberate recall: Empowering llm
  personal assistant with graph-structured long-term memory.
\newblock In \emph{Findings of the Association for Computational Linguistics:
  ACL 2025}, pages 17533--17547, 2025{\natexlab{b}}.

\bibitem[Park et~al.(2023)Park, O'Brien, Cai, Morris, Liang, and
  Bernstein]{park2023generative}
Joon~Sung Park, Joseph O'Brien, Carrie~Jun Cai, Meredith~Ringel Morris, Percy
  Liang, and Michael~S Bernstein.
\newblock Generative agents: Interactive simulacra of human behavior.
\newblock In \emph{Proceedings of the 36th annual acm symposium on user
  interface software and technology}, pages 1--22, 2023.

\bibitem[Conklin and Smith(2023)]{conklin2023compositionality}
Henry Conklin and Kenny Smith.
\newblock Compositionality with variation reliably emerges in neural networks.
\newblock In \emph{Proceedings of the International Conference on Learning
  Representations}, pages 32032--32051, 2023.

\bibitem[Ruan et~al.(2025)Ruan, Huang, Wen, and Sun]{ruan2025benchmarking}
Kai Ruan, Mowen Huang, Ji-Rong Wen, and Hao Sun.
\newblock Benchmarking llms' swarm intelligence.
\newblock \emph{arXiv preprint arXiv:2505.04364}, 2025.

\bibitem[Lazaridou et~al.(2018)Lazaridou, Hermann, Tuyls, and
  Clark]{lazaridou2018emergence}
Angeliki Lazaridou, Karl~Moritz Hermann, Karl Tuyls, and Stephen Clark.
\newblock Emergence of linguistic communication from referential games with
  symbolic and pixel input.
\newblock In \emph{Proceedings of the International Conference on Learning
  Representations}, pages 417--429, 2018.

\bibitem[Brighton and Kirby(2006)]{brighton2006understanding}
Henry Brighton and Simon Kirby.
\newblock Understanding linguistic evolution by visualizing the emergence of
  topographic mappings.
\newblock \emph{Artificial life}, 12\penalty0 (2):\penalty0 229--242, 2006.

\bibitem[Zion et~al.(2024)Zion, Carmeli, Paradise, and
  Belinkov]{zion2024semantics}
Rotem~Ben Zion, Boaz Carmeli, Orr Paradise, and Yonatan Belinkov.
\newblock Semantics and spatiality of emergent communication.
\newblock In \emph{Proceedings of the 38th International Conference on Neural
  Information Processing Systems}, pages 110156--110196, 2024.

\bibitem[Korbak et~al.(2020)Korbak, Zubek, and
  R{\k{a}}czaszek-Leonardi]{korbak2020measuring}
Tomasz Korbak, Julian Zubek, and Joanna R{\k{a}}czaszek-Leonardi.
\newblock Measuring non-trivial compositionality in emergent communication.
\newblock \emph{arXiv preprint arXiv:2010.15058}, 2020.

\bibitem[Lu et~al.(2020)Lu, Henchion, and Mac~Namee]{lu2020diverging}
Jinghui Lu, Maeve Henchion, and Brian Mac~Namee.
\newblock Diverging divergences: Examining variants of jensen shannon
  divergence for corpus comparison tasks.
\newblock In \emph{Proceedings of the Twelfth Language Resources and Evaluation
  Conference}, pages 6740--6744, 2020.

\bibitem[Altmann et~al.(2017)Altmann, Dias, and
  Gerlach]{altmann2017generalized}
Eduardo~G Altmann, La{\'e}rcio Dias, and Martin Gerlach.
\newblock Generalized entropies and the similarity of texts.
\newblock \emph{Journal of Statistical Mechanics: Theory and Experiment},
  2017\penalty0 (1):\penalty0 014002, 2017.

\bibitem[Men{\'e}ndez et~al.(1997)Men{\'e}ndez, Pardo, Pardo, and
  Pardo]{menendez1997jensen}
Mar{\'\i}a~Luisa Men{\'e}ndez, Julio~Angel Pardo, Leandro Pardo, and Mar{\'\i}a
  del~C Pardo.
\newblock The jensen-shannon divergence.
\newblock \emph{Journal of the Franklin Institute}, 334\penalty0 (2):\penalty0
  307--318, 1997.

\bibitem[Taniguchi et~al.(2024)Taniguchi, Ueda, Nakamura, Suzuki, and
  Taniguchi]{taniguchi2024generative}
Tadahiro Taniguchi, Ryo Ueda, Tomoaki Nakamura, Masahiro Suzuki, and Akira
  Taniguchi.
\newblock Generative emergent communication: Large language model is a
  collective world model.
\newblock \emph{arXiv preprint arXiv:2501.00226}, 2024.

\bibitem[Tao et~al.(2024)Tao, Liu, Dou, Muennighoff, Wan, Luo, Lin, and
  Wong]{tao2024scaling}
Chaofan Tao, Qian Liu, Longxu Dou, Niklas Muennighoff, Zhongwei Wan, Ping Luo,
  Min Lin, and Ngai Wong.
\newblock Scaling laws with vocabulary: Larger models deserve larger
  vocabularies.
\newblock In \emph{Proceedings of the Advances in Neural Information Processing
  Systems}, pages 114147--114179, 2024.

\bibitem[Rytting and Wingate(2021)]{rytting2021leveraging}
Christopher~Michael Rytting and David Wingate.
\newblock Leveraging the inductive bias of large language models for abstract
  textual reasoning.
\newblock In \emph{Proceedings of the 35th International Conference on Neural
  Information Processing Systems}, pages 17111--17122, 2021.

\bibitem[Si et~al.(2023)Si, Friedman, Joshi, Feng, Chen, and
  He]{si2023measuring}
Chenglei Si, Dan Friedman, Nitish Joshi, Shi Feng, Danqi Chen, and He~He.
\newblock Measuring inductive biases of in-context learning with underspecified
  demonstrations.
\newblock In \emph{Proceedings of the 61st Annual Meeting Of The Association
  For Computational Linguistics}, 2023.

\bibitem[Kulesza and Taskar(2011)]{kulesza2011k}
Alex Kulesza and Ben Taskar.
\newblock k-dpps: fixed-size determinantal point processes.
\newblock In \emph{Proceedings of the 28th International Conference on
  International Conference on Machine Learning}, pages 1193--1200, 2011.

\end{thebibliography}

\appendix

\clearpage

\section{Implementation Details}
\label{sec:setting_details}
\subsection{Model Parameters}
We present the model parameter configuration in Table \ref{tab:model_parameter}.
The results of the sensitivity analysis for the parameters can be found in Appendix \ref{sec:sensitivity_analysis}.

\begin{table}[]
    \centering
    \caption{Model parameter configuration.}
    \scalebox{1}{
    \begin{tabular}{ccc}
    \hline
         Model  &Temperature    &Top P\\
         \hline
         Qwen3-max   &1.0   &0.8\\
         Deepseek-V3   &1.0   &0.8\\
         ChatGPT-5   &1.0   &0.8\\
         \hline
         
    \end{tabular}
    }
    
    \label{tab:model_parameter}
\end{table}

\subsection{Evaluation Metrics}

Here, we provide the mathematical formulation of the evaluation metrics.

\noindent
    \textbf{Game score:} The game score assesses the extent to which the speaker and the listener can successfully coordinate to accomplish a specified task via communication.
    For the referential game, both agents get a score of 1 if the listener selects the target object, and 0 otherwise. For SwarmBench, the scoring of each task follows the procedure described in \citet{ruan2025benchmarking}.

\noindent
    \textbf{Topsim:}
    Let $DO_{i,j}$ be the Hamming distance between objects $o_i$ and $o_j$, $DM_{i,j}$ be the Levenshtein distance between messages $m_i$ and $m_j$. Then, Topsim is defined as the Spearman rank correlation of these two distance metrics, namely:
    \begin{equation}
    \footnotesize
       \text{Topsim}= \frac{\mathbb{E}_{i,j}[(R(DO_{i,j}-\mu_{R(DO)})(R(DM_{i,j}-\mu_{R(DM)})]}{\sigma_{R(DO)}\sigma_{R(DM)}}
    \end{equation}
    where $R(\cdot)$ denotes the rank of the element in the list.

\noindent
    \textbf{Homonymy and Synonymy:} These two metrics quantify the correspondence between characters and attributes, and are formally defined as:
    \begin{equation}
    \footnotesize
        \text{Homonymy}=\mathbb{E}_{j,c,m}[\frac{min_{p} \{ H(v_j|c_p=c) \}}{log|\mathcal{A}_j|}]
    \end{equation}
    \begin{equation}
    \footnotesize
        \text{Synonymy}=\mathbb{E}_{j,a,m}[\frac{min_{p} \{ H(c_p|a_j=a) \}}{log|\mathcal{V}|}]
    \end{equation}
    where $j \in \{1,...,K\}$, $c \in \mathcal{V}$, and $p \in \{1,...,|m|\}$.

\subsection{Referential Game Settings}
The referential game is a standard testbed in linguistics and multi-agent communication research. 
In this task, the speaker and the listener are supposed to coordinate through message exchange to identify a target object $o_t$ from a candidate set that includes the target object and several distractors.
Both agents receive a feedback $f_t$ of 1 if the selection is correct and 0 otherwise.
Each object is represented as a tuple consisting of multiple attributes, where each attribute takes values from a predefined set. 
% The overall goal is to maximize the interaction success rate.
% In this section, we present the experimental setup, evaluation metrics, baselines, and the main results and discussion.
% Our experiments are driven by the following research questions: (RQ1) Can LLMs gradually evolve an effective language within the proposed framework? (RQ2) Can an established language be transferred to another LLM, which does not have access to the original context, using the proposed method?
For the meaning space, we set the number of attributes to 5 and assign each attribute five possible values, resulting in a total semantic space size of $5^5=3125$. 
For the message space, the alphabet is defined to contain eight consonants (g, h, k, l, m, n, p, w) and five vowels (a, e, i, o, u), following the settings in \citet{kouwenhoven2025shaping, kouwenhoven2025searching}. 
% We do not impose constraints on message length. 
Experimental results under different sizes of alphabet and meaning space are provided in Appendix \ref{sec:ablation_alphabet_size} and \ref{sec:ablation_meaning_space}.
% During the language emergence process, we set the total number of rounds to 5, with each round consisting of $T=10$ interactions. 
% At the end of each round, we evaluate the current speaker–listener pair by running 30 independent interaction trials and report the performance as the round-level result.
% After each round, we evaluate performance by sampling 50 test instances and report the corresponding results. We ensure that the target object sampled in each interaction is unique.
% During language emergence, each round is consists of $T=10$ interactions, meaning that the speaker and listener perform reflection and summarization after every 10 interactions. Each experiment consists of 50 interaction rounds, and the target object is guaranteed to be unique in every round.
% For language transfer, we set the number of demonstrations $l=10$. The impact of different values of $l$ on language transfer performance is reported in the Appendix \ref{sec:ablation_l}.
% After the transfer, we evaluate the performance of the new speaker and listener by running 30 interaction trials.
% The number of distractors in each interaction is set to 3.
% For language transfer, the migration context includes the most recent $l=10$ interaction histories. 

\subsection{SwarmBench Settings}
\label{sec:swarmbench_setting}
SwarmBench provides a simulation environment in which multiple LLM-driven agents operate and interact within a $L \times L$ 2D grid world. At each discrete time step, agents observe a local $k \times k$ grid view, together with messages from other agents in the previous step, to produce an action and a message for broadcast. The benchmark comprises a suite of cooperative multi-agent tasks, including:

\begin{itemize}
    \item \textbf{Pursuit:} Agents must collaboratively track and corner a faster-moving prey. Agents receive a reward when at least two agents successfully enclose the prey. This task tests coordination for containment, potentially aided by communication.
    \item \textbf{Synchronization:} Agents aim to synchronize an internal binary state across the swarm and collectively alternate this state via a \textit{SWITCH} action. Agents receive a reward if them successfully synchronize their states at the same time. This task assesses consensus formation leveraging local cues and communication.
    \item \textbf{Foraging:} Agents navigate an environment with walls to find a food source, transport it to a nest , changing appearance when carrying. Agents receive a reward when they successfully deliver the food to the target location. This task evaluates exploration, pathfinding, and potential communication-driven task allocation.
    \item \textbf{Flocking:} Agents must move as a cohesive group, maintaining alignment and separation while potentially navigating towards a target or avoiding obstacles. Agents receive a reward when they arrange themselves to match a predefined target shape (e.g. a $3 \times 3$ hollow square). This task tests emergent formation control and coordinated movement.
\end{itemize}

Following the settings in \citep{ruan2025benchmarking}, we set the number of agents to 10, with $L=10$ and $k=5$.
As agents in SwarmBench concurrently act as both speakers and listeners, we impose an ordered protocol in which each agent first acts as a listener and then as a speaker—i.e., decision-making precedes message generation.
We implement Dial2Lang by modifying the original prompting in SwarmBench, as illustrated in Appendix \ref{sec:prompts}.
The total number of rounds is set to 5, with each round consisting of 10 interaction steps.
% All experiments are repeated 10 times.
% Since all agents simultaneously act as both speakers and listeners in SwarmBench, we construct each agent’s dialogue record as $d_t=\{o_t,m_t,\widetilde{m}_t,f_t\}$, where $m_t$ denotes the message generated by the agent, and $\widetilde{m}_t$ denotes the messages received from other agents. For language transfer, each demonstration is constructed as $\{o_t,m_t,\widetilde{m}_t\}$.
% We implement Dial2Lang by modifying the original prompting in SwarmBench, as illustrated in Figure X.

\subsection{Prompts}
\label{sec:prompts}
We present the prompts for the referential game in Table \ref{tab:prompt_speaker_rg} and Table \ref{tab:prompt_listener_rg}, and the prompt for SwarmBench in Table \ref{tab:prompt_speaker_swarmbench} and Table \ref{tab:prompt_listener_swarmbench}.

\begin{table}[htbp]
\centering
\caption{Prompts for the speaker in the referential game. 
% We use different colors to highlight information derived from the language memories of both agents.
}
\renewcommand{\arraystretch}{1.35}
\setlength{\tabcolsep}{6pt}
\small

\begin{tabular}{>{\centering\arraybackslash}m{1.75cm}|
                m{11.75cm}}
\toprule
\textbf{Operation} & \centering\textbf{Prompt} \tabularnewline
\midrule

\makecell[c]{Message\\generation}  &You are a language learner who has to learn an artificial language with words and their corresponding features. Your task is to generate a message such that your communication partner can guess the correct meaning of the message.  You can also see the past interactions and the reflection for this round. Feedback indicates whether the listener has correctly understood your meaning, where 1 represents success and 0 represents failure. You need to generate the message for the target object based on this information. The message you generate can only contain eight consonants (g, h, k, l, m, n, p, w) and five vowels (a, e, i, o, u), and no other letters are allowed. Only respond with the message. \par 
[Previous interaction history]: <\textit{records drawn from the speaker's dialogue}> \par    [Reflection]: <\textit{reflection drawn from the speaker's insights}>  \par    [Target object]: <\textit{target object in this interaction}>
% [Previous interaction history]: \colorbox[rgb]{0.88, 0.83, 0.90}{<records drawn from the speaker's dialogue>} \par    [Reflection]:   \colorbox[rgb]{0.85, 0.89, 0.95}{<reflection drawn from the speaker's insights>}  \par    [Target object]: <target object in this interaction>
\\ \midrule

\makecell[c]{Insight\\generation}  &You are a language learner who has to learn an artificial language with messages and their corresponding features. Your task is to generate a message such that your communication partner can guess the correct meaning of the message.  Last round, you produced several messages, and the listener tried to interpret them. Feedback indicates whether the listener has correctly understood your meaning, where 1 represents success and 0 represents failure. Based on this feedback, propose how to refine your language to improve communication. Please include: Error Analysis: Which signals likely caused misunderstanding and why. Pattern Suggestions: How to make the language more consistent and distinguishable. Strategy: Your overall plan for the next round. Here provides the past interaction history: \par 
[Previous interaction history]: <\textit{records drawn from the speaker's dialogue}>
% [Previous interaction history]: \colorbox[rgb]{0.88, 0.83, 0.90}{<records drawn from the speaker's dialogue>}
\\  \midrule

\makecell[c]{Language\\transfer}   &Your task is to generate a message such that your communication partner can guess the correct meaning of the message. Below are several example messages along with their corresponding meanings. Try to produce messages in the exact style described below. The message you generate can only contain eight consonants ( g, h, k, l, m, n, p, w) and five vowels (a, e, i, o, u), and no other letters are allowed. \par [Example]: <\textit{demonstrations drawn from the transferable linguistic knowledge for speaker}> \par    [Insight]: <\textit{role-specific insight drawn from the transferable linguistic knowledge for speaker}> \\

% \midrule
\bottomrule
\end{tabular}
\label{tab:prompt_speaker_rg}
\end{table}

\begin{table}[htbp]
\centering
\caption{Prompts for the listener in the referential game.
% We use different colors to highlight information derived from the language memories of both agents.
}
\renewcommand{\arraystretch}{1.35}
\setlength{\tabcolsep}{6pt}
\small

\begin{tabular}{>{\centering\arraybackslash}m{1.75cm}|
                m{11.75cm}}
\toprule
\textbf{Operation} & \centering\textbf{Prompt} \tabularnewline
\midrule
\makecell[c]{Message\\interpretation}  &You are a language learner who has to learn an artificial language with messages and their corresponding features. Your task is to understand the message generated by your communication partner and choose the corresponding entry from the multiple options I provide. You can also see past interactions and the summarization of this round. Feedback indicates whether you have correctly understood speaker's meaning, where 1 represents success and 0 represents failure. You need to guess the meaning for the message in the current interaction based on this information and choose an object from the candidate set. Respond only with the number of the selected option. \par 
[Previous interaction history]: \textit{<records drawn from the listener's dialogue>} \par    [Summarization]: \textit{<summarization drawn from the listener's insights>}  \par    [Message]: <\textit{message generated by the speaker}>    \par    [Candidate set]: <\textit{candidate set for this interaction}>
% [Previous interaction history]: \colorbox[rgb]{0.88, 0.83, 0.90}{<records drawn from the listener's dialogue>} \par    [Summarization]: \colorbox[rgb]{0.83, 0.91, 0.82}{<summarization drawn from the listener's insights>}  \par    [Message]: <message generated by the speaker>    \par    [Candidate set]: <candidate set for this interaction>
\\ \midrule

\makecell[c]{Insight\\generation}   &You are a language learner who has to learn an artificial language with messages and their corresponding features. Your task is to generate a message such that your communication partner can guess the correct meaning of the message.  Last round, you produced several messages, and the listener tried to interpret them. Feedback indicates whether the listener has correctly understood your meaning, where 1 represents success and 0 represents failure. Based on these results, summarize your current understanding of the meaning of each message. Please include: Word Meaning Hypothesis: Your best guess of what each message refers to or encodes. Confidence Level: How confident you are in each guess (e.g., high / medium / low). Evidence: Which trials (successes or failures) support your interpretation. Uncertainties: Any ambiguities or alternative interpretations. Here provides the past interaction history: \par 
[Previous interaction history]: \textit{<records drawn from the listener's dialogue>}
% [Previous interaction history]: \colorbox[rgb]{0.88, 0.83, 0.90}{<records drawn from the listener's dialogue>}
\\  \midrule

\makecell[c]{Language\\transfer}   &Your task is to understand the message generated by your communication partner and choose the corresponding entry from the multiple options I provide. Below are several example messages along with their corresponding meanings. Try to infer the underlying language encoding and structure, and predict the meaning of the message I provide based on this information.    \par [Example]: \textit{<demonstrations drawn from the transferable linguistic knowledge for listener>} \par  [Insight]: \textit{<role-specific insight drawn from the transferable linguistic knowledge for listener>}\\

\bottomrule
\end{tabular}
\label{tab:prompt_listener_rg}
\end{table}

\begin{table}[htbp]
\centering
\caption{Prompts for the speaker in SwarmBench.}
\renewcommand{\arraystretch}{1.35}
\setlength{\tabcolsep}{6pt}
\small

\begin{tabular}{>{\centering\arraybackslash}m{1.75cm}|
                m{11.75cm}}
\toprule
\textbf{Operation} & \centering\textbf{Prompt} \tabularnewline
\midrule

% \makecell[c]{Decision\\making}  &You are Agent <\textit{agent\_id}>, operating in a multi-agent environment. Your goal is to complete the task through exploration and collaboration. \par Task description: <\textit{task\_description}> \par Interaction number: <\textit{interaction\_number}> \par  Your current observation: <\textit{local\_observation}>  \par Message you received: <\textit{received messages}>   \par Available actions: <\textit{available\_actions}> \par   Simulation rules: <\textit{rules}>   \par   \textbf{The following are your past local observation and received messages, along with your summarization on message interpretation in this round.}    \par    \textbf{[Previous interaction history]: \textit{<records drawn from the listener's dialogue>}} 
% % \par    \textbf{[Reflection]: \textit{<reflection drawn from the listener's insights>}}  
% \par    \textbf{[Summarization]: \textit{<summarization drawn from the listener's insights>}}  \par    Please think carefully and choose your next action. You will need to collaborate with other agents to successfully complete the task.   
% % \par    Your response should include:   \par    1. Analysis of the current situation    \par    2. Your decision and reasoning  \par    3. The message to be left (if any)    
% \\ \midrule

\makecell[c]{Message\\generation}  &You are Agent <\textit{agent\_id}>, operating in a multi-agent environment. Your goal is to complete the task through exploration and collaboration. \par Task description: <\textit{task\_description}> \par Interaction number: <\textit{interaction\_number}> \par  Your current observation: <\textit{local\_observation}>  \par   The following are your past local observation and generated message, along with your reflection on message generation in this round.    \par    [Previous interaction history]: \textit{<records drawn from the speaker's dialogue>} \par 
[Reflection]: \textit{<reflection drawn from the speaker's insights>}  \par    
% \textbf{[Summarization]: \textit{<summarization drawn from the listener's insights>}}  \par    
Please think carefully and generate a message for broadcast. You will need to collaborate with other agents to successfully complete the task.   
% \par    Your response should include:   \par    1. Analysis of the current situation    \par    2. Your decision and reasoning  \par    3. The message to be left (if any)    
\\ \midrule

\makecell[c]{Insight\\generation}   &You are Agent \{\textit{agent\_id}\}, operating in a multi-agent environment. Your goal is to complete the task through exploration and collaboration. \par
Task description: <\textit{task\_description}> \par 
The following records include your local observation–message pairs from the last rounds, along with the corresponding scores.
Based on this information, propose how to refine your language to improve communication. Please include: Error Analysis: Which signals likely caused misunderstanding and why. Pattern Suggestions: How to make the language more consistent and distinguishable. Strategy: Your overall plan for the next round. Here provides the past interaction history: \par [Previous interaction history]: \textit{<records drawn from the speaker's dialogue>}
\\  \midrule

% \makecell[c]{\textbf{Insight}\\\textbf{generation}\\\textbf{(Summarization)}}&\textbf{You are Agent \{\textit{agent\_id}\}, operating in a multi-agent environment. Your goal is to complete the task through exploration and collaboration. The following records include your local observation–message pairs from the last rounds, along with the corresponding scores.
% Based on these results, summarize your current understanding of the meaning of each message. Please include: Word Meaning Hypothesis: Your best guess of what each message refers to or encodes. Confidence Level: How confident you are in each guess (e.g., high / medium / low). Evidence: Which trials (successes or failures) support your interpretation. Uncertainties: Any ambiguities or alternative interpretations. Here provides the past interaction history:} \par \textbf{[Previous interaction history]: \textit{<records drawn from the listener's dialogue>}}
% \\  \midrule

\makecell[c]{Language\\transfer}
&You are Agent \{\textit{agent\_id}\}, operating in a multi-agent environment. Your goal is to complete the task through exploration and collaboration. \par
Task description: <\textit{task\_description}> \par 
Interaction number: <\textit{interaction\_number}> \par  
Your current observation: <\textit{local\_observation}> \par 
Below are several example messages along with their corresponding meanings. Try to produce messages in the exact style described below.  \par [Example]: \textit{<demonstrations drawn from the transferable linguistic knowledge for speaker>} \par    [Insight]: \textit{<role-specific insight drawn from the transferable linguistic knowledge for speaker>} \\

% \midrule
\bottomrule
\end{tabular}
\label{tab:prompt_speaker_swarmbench}
\end{table}

\begin{table}[htbp]
\centering
\caption{Prompts for listener in SwarmBench.}
\renewcommand{\arraystretch}{1.35}
\setlength{\tabcolsep}{6pt}
\small

\begin{tabular}{>{\centering\arraybackslash}m{1.75cm}|
                m{11.75cm}}
\toprule
\textbf{Operation} & \centering\textbf{Prompt} \tabularnewline
\midrule

\makecell[c]{Decision\\making}  &You are Agent <\textit{agent\_id}>, operating in a multi-agent environment. Your goal is to complete the task through exploration and collaboration. \par Task description: <\textit{task\_description}> \par Interaction number: <\textit{interaction\_number}> \par  Your current observation: <\textit{local\_observation}>  \par Message you received: <\textit{received messages}>   \par Available actions: <\textit{available\_actions}> \par   Simulation rules: <\textit{rules}>   \par   The following are your past local observation and received messages, along with your summarization on message interpretation in this round.    \par    [Previous interaction history]: \textit{<records drawn from the listener's dialogue>}
% \par    \textbf{[Reflection]: \textit{<reflection drawn from the listener's insights>}}  
\par   [Summarization]: \textit{<summarization drawn from the listener's insights>}  \par    Please think carefully and choose your next action. You will need to collaborate with other agents to successfully complete the task.   
% \par    Your response should include:   \par    1. Analysis of the current situation    \par    2. Your decision and reasoning  \par    3. The message to be left (if any)    
\\ \midrule

\makecell[c]{Insight\\generation}   &You are Agent <\textit{agent\_id}>, operating in a multi-agent environment. Your goal is to complete the task through exploration and collaboration. \par Task description: <\textit{task\_description}>   \par The following records include your local observation and received messages from the last rounds, along with the corresponding scores.
Based on these results, summarize your current understanding of the meaning of each message. Please include: Word Meaning Hypothesis: Your best guess of what each message refers to or encodes. Confidence Level: How confident you are in each guess (e.g., high / medium / low). Evidence: Which trials (successes or failures) support your interpretation. Uncertainties: Any ambiguities or alternative interpretations. Here provides the past interaction history: \par [Previous interaction history]: \textit{<records drawn from the listener's dialogue>}
\\  \midrule

\makecell[c]{Language\\transfer}   &You are Agent \{\textit{agent\_id}\}, operating in a multi-agent environment. Your goal is to complete the task through exploration and collaboration. \par
Task description: <\textit{task\_description}> \par 
Interaction number: <\textit{interaction\_number}> \par  
Your current observation: <\textit{local\_observation}> \par  
Below are several example messages along with their corresponding meanings. Try to infer the underlying language encoding and structure, and predict the meaning of the message I provide based on this information.    \par [Example]: \textit{<demonstrations drawn from the transferable linguistic knowledge for listener>} \par  [Insight]: \textit{<role-specific insight drawn from the transferable linguistic knowledge for listener>}\\

% \midrule
\bottomrule
\end{tabular}
\label{tab:prompt_listener_swarmbench}
\end{table}

\begin{algorithm}[t]
\caption{Memory-Driven Language Emergence}
\label{alg:dial2lang_emergent_algx}
\small
\begin{algorithmic}[1]
\Require Speaker LLM $S$, Listener LLM $L$; 
rounds $R$; insight generation interval $T$;
prompt templates \textsc{Speak}, \textsc{Listen}, \textsc{Reflect}, \textsc{Summarize}.
% \Ensure Dialogue record $D$; insight sequences $I^{spk}$ and $I^{lst}$.

\State $\mathcal{D}_0^{spk} \gets \emptyset$, $\mathcal{D}_0^{lst} \gets \emptyset$,$\mathcal{I}_0^{spk} \gets \emptyset$, $\mathcal{I}_0^{lst} \gets \emptyset$
, $\widetilde{\mathcal{D}}^{spk} \gets \emptyset$, $\widetilde{\mathcal{D}}^{lst} \gets \emptyset$
\For{round $k=1$ to $R$}
    \If {$k=1$}
        \State $z^{spk}_{latest} \gets \emptyset, z^{lst}_{latest} \gets \emptyset,$
    \Else
        \State $z^{spk}_{latest} \gets z^{spk}_{k-1}, z^{lst}_{latest} \gets z^{lst}_{k-1}$
    \EndIf
    % \State $D_k \gets \emptyset$
    \For{$j=1$ to $T$}
        \State $t \gets (k-1)T+j$
        % \State Sample target object $o_t$, build candidate set $\mathcal{C}_t$

        % \State $\widetilde{\mathcal{D}}^{spk} \gets$ sample 
        
        \State Speaker generate a message $m_t \gets S(\textsc{Speak}(\widetilde{\mathcal{D}}^{spk}, z^{spk}_{lastest}, o_t^{spk}))$

        % \State Construct $\mathcal{C}_t = \{o_t\} \cup \textsc{Distractors}(C-1)$
        
        \State Listener receive the message and take an action $a_t \gets L(\textsc{Listen}(\widetilde{\mathcal{D}}^{lst}, z^{lst}_{latest}, o_t^{lst}, m_t))$
        
        \State Execute $a_t$ and receive feedback $f_t$ from the environment
        \State Construct new record $d_t^{spk} \gets (o_t^{spk}, m_t, f_t), d_t^{lst} \gets (o_t^{lst}, m_t, f_t),$
        \State Update the dialogue $\mathcal{D}_t^{spk} \gets \mathcal{D}_{t-1}^{spk} \cup \{ d_t^{spk}\}, \mathcal{D}_t^{lst} \gets \mathcal{D}_{t-1}^{lst} \cup \{ d_t^{lst} \}$
    \EndFor
    % \If {$t \% T==0$}
        \State $\widetilde{\mathcal{D}}^{spk} \gets \{d_\tau^{spk}|(k-1)T+1 \leq \tau \leq kT \}, \widetilde{\mathcal{D}}^{lst} \gets \{d_\tau^{lst}|(k-1)T+1 \leq \tau \leq kT \}$

        \State Generate insight $z^{spk}_k \gets S(\textsc{Reflect}(\widetilde{\mathcal{D}}^{spk})), z^{lst}_k \gets L(\textsc{Summarize}(\widetilde{\mathcal{D}}^{lst}))$
        \State $\mathcal{I}^{spk}_{kT} \gets \mathcal{I}_{(k-1)T}^{spk} \cup \{z_k^{spk}\}$, $\mathcal{I}^{lst}_{kT} \gets \mathcal{I}_{(k-1)T}^{lst} \cup \{z_k^{lst}\}$
    % \EndIf
\EndFor
% \State \Return $D, I^{spk}, I^{lst}$
\end{algorithmic}
\end{algorithm}

\section{Algorithm}
\label{sec:algorithm}
We present the memory-driven language emergence process of Dial2Lang in Algorithm \ref{alg:dial2lang_emergent_algx}.

\section{Additional Results and Analysis on the Referential Game}
\label{sec:appendix}

\subsection{Analysis of LLM Sampling Parameters}
\label{sec:sensitivity_analysis}
Table \ref{tab:varying_temp} and Table \ref{tab:varying_topp} report the performance of Dial2Lang under varying temperature and top-p settings. The results indicate that higher values of temperature and top-p generally lead to improved language emergence performance, suggesting that increased message diversity facilitates more effective coordination between agents.

\begin{table}
    \centering
    \caption{Score ($\uparrow$) under different temperature settings. Here, the speaker and listener are powered by the same model. We set top-p = 0.8.}
    
    \scalebox{0.8}{
    \begin{tabular}{cccc}
        \hline
         Temp.  & Qwen3-max & Deepseek-V3 & ChatGPT-5 \\
        \hline
        0.2 & 0.68$\pm$0.07 & 0.78$\pm$0.08 & 0.81$\pm$0.09 \\
        0.4 & 0.75$\pm$0.08 & 0.81$\pm$0.12 & 0.82$\pm$0.10 \\
        0.6 & 0.71$\pm$0.12 & 0.78$\pm$0.11 & 0.85$\pm$0.09 \\
        0.8 & 0.79$\pm$0.10 & 0.80$\pm$0.09 & 0.83$\pm$0.08 \\
        1.0 & 0.76$\pm$0.08 & 0.83$\pm$0.06 & 0.88$\pm$0.07 \\
        \hline
    \end{tabular}
    }
    
    \label{tab:varying_temp}
\end{table}

\begin{table}
    \centering
    \caption{Score ($\uparrow$) under different top-p settings. Here, the speaker and listener are powered by the same model. We set temperature = 1.0.}
    
    \scalebox{0.8}{
    \begin{tabular}{cccc}
        \hline
         Top-p  & Qwen3-max & Deepseek-V3 & ChatGPT-5 \\
        \hline
        0.2 & 0.73$\pm$0.09 & 0.81$\pm$0.11 & 0.84$\pm$0.12 \\
        0.4 & 0.71$\pm$0.06 & 0.83$\pm$0.13 & 0.83$\pm$0.08 \\
        0.6 & 0.74$\pm$0.06 & 0.79$\pm$0.10 & 0.87$\pm$0.12 \\
        0.8 & 0.76$\pm$0.08 & 0.83$\pm$0.06 & 0.88$\pm$0.07 \\
        1.0 & 0.74$\pm$0.11 & 0.84$\pm$0.07 & 0.85$\pm$0.14 \\
        \hline
    \end{tabular}
    }
    
    \label{tab:varying_topp}
\end{table}

\subsection{Language Emergence Performance on Deepseek-V3 and ChatGPT-5}
\label{sec:ec_Deepseek&gpt}

\begin{figure*}[t]
    \begin{minipage}{1\textwidth}
        \centering
        \subfigure{
            \centering
            \includegraphics[width=1\textwidth]{fig/common_legend.pdf}}
    \end{minipage}
    \vspace{-2em}
    
    \setcounter{subfigure}{0}
    
    \begin{minipage}{1\linewidth}
	\centering
    	\subfigure[Score ($\uparrow$)]{
    		\begin{minipage}[b]{0.23\textwidth}
    		\centering
       	 	\includegraphics[width=1\textwidth]{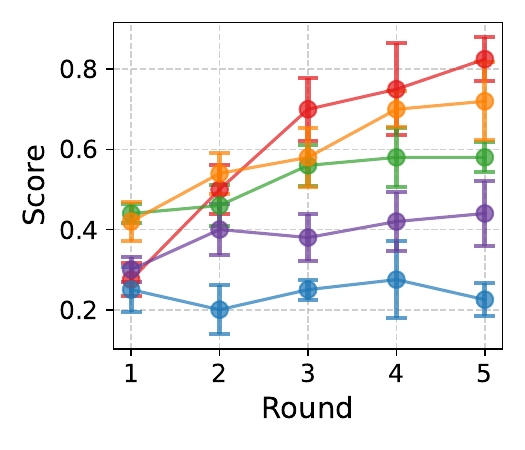}
    		\end{minipage}
    		% \label{fig:env1}
    	}
    	\subfigure[Topsim ($\uparrow$)]{
    		\begin{minipage}[b]{0.23\textwidth}
    		\centering
   		 	\includegraphics[width=1\textwidth]{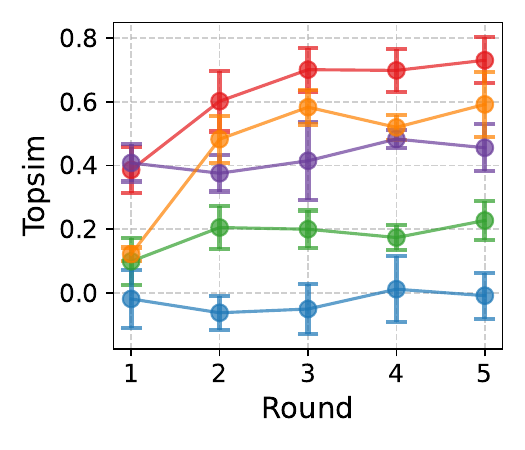}
    		\end{minipage}
    		% \label{fig:env2}
    	}
        \subfigure[Homonymy ($\downarrow$)]{
    		\begin{minipage}[b]{0.23\textwidth}
    		\centering
   		 	\includegraphics[width=1\textwidth]{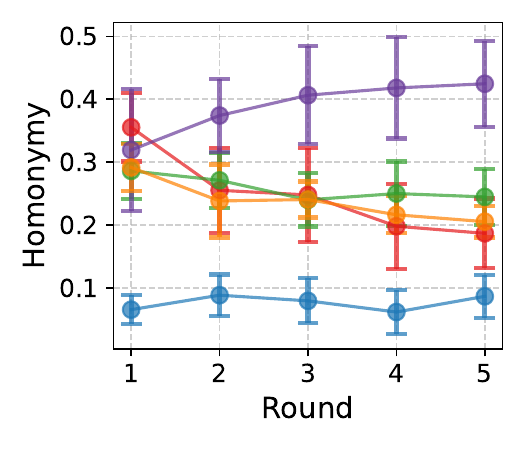}
    		\end{minipage}
    		% \label{fig:env2}
    	}
        \subfigure[Synonymy ($\downarrow$)]{
    		\begin{minipage}[b]{0.23\textwidth}
    		\centering
   		 	\includegraphics[width=1\textwidth]{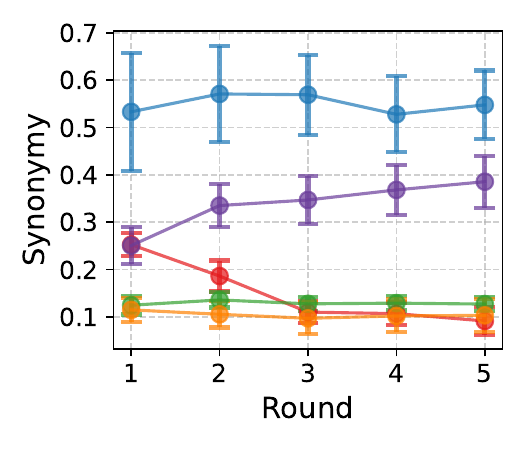}
    		\end{minipage}
    		% \label{fig:env2}
    	}
    \end{minipage}
	\caption{Language emergence performance on Deepseek-V3 across rounds.}
    \label{fig:ec_Deepseek}
\end{figure*}

\begin{figure*}
    \begin{minipage}{1\textwidth}
        \centering
        \subfigure{
            \centering
            \includegraphics[width=1\textwidth]{fig/common_legend.pdf}}
    \end{minipage}
    \vspace{-2em}
    
    \setcounter{subfigure}{0}
    
    \begin{minipage}{1\linewidth}
	\centering
    	\subfigure[Score ($\uparrow$)]{
    		\begin{minipage}[b]{0.23\textwidth}
    		\centering
       	 	\includegraphics[width=1\textwidth]{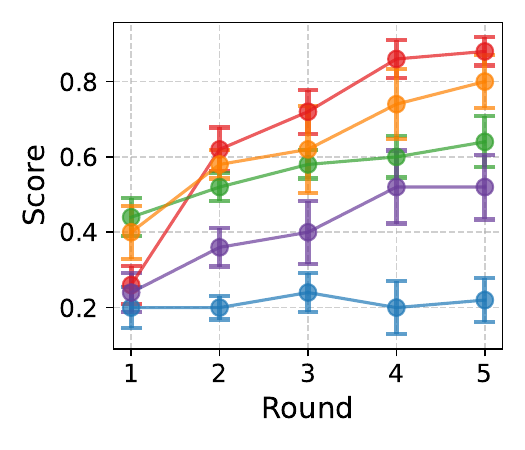}
    		\end{minipage}
    		% \label{fig:env1}
    	}
    	\subfigure[Topsim ($\uparrow$)]{
    		\begin{minipage}[b]{0.23\textwidth}
    		\centering
   		 	\includegraphics[width=1\textwidth]{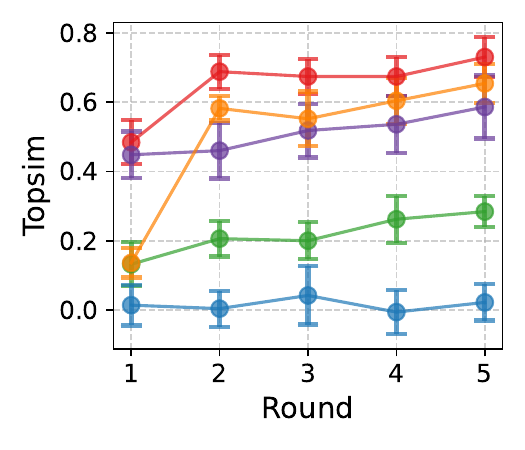}
    		\end{minipage}
    		% \label{fig:env2}
    	}
        \subfigure[Homonymy ($\downarrow$)]{
    		\begin{minipage}[b]{0.23\textwidth}
    		\centering
   		 	\includegraphics[width=1\textwidth]{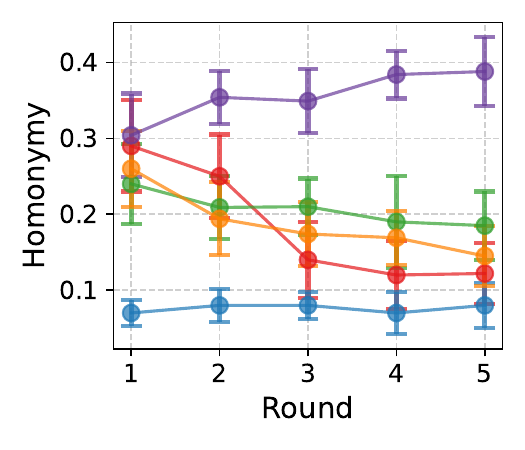}
    		\end{minipage}
    		% \label{fig:env2}
    	}
        \subfigure[Synonymy ($\downarrow$)]{
    		\begin{minipage}[b]{0.23\textwidth}
    		\centering
   		 	\includegraphics[width=1\textwidth]{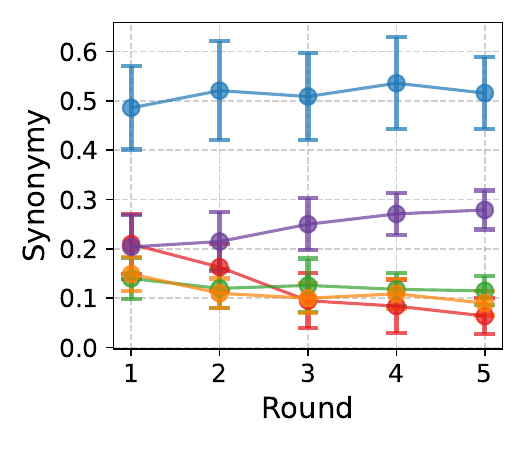}
    		\end{minipage}
    		% \label{fig:env2}
    	}
    \end{minipage}
	\caption{Language emergence performance on ChatGPT-5 across rounds.}
    \label{fig:ec_gpt}
\end{figure*}

Fig. \ref{fig:ec_Deepseek} and Fig. \ref{fig:ec_gpt} report the language emergence results on Deepseek-V3 and ChatGPT-5, respectively. The observed phenomena are consistent with the results obtained on Qwen3-max shown in Fig. \ref{fig:performance_over_round}. Compared with the baseline, Dial2Lang achieves higher score, and the learned language exhibits strong compositionality and consistency.

% \begin{figure*}
%     \centering
%     \includegraphics[width=0.98\linewidth]{fig/round_evolve_Deepseek.pdf}
%     \caption{Performance on Deepseek-V3 across rounds.}
%     \label{fig:ec_Deepseek}
% \end{figure*}

% \begin{figure*}
%     \centering
%     \includegraphics[width=0.98\linewidth]{fig/round_evolve_gpt.pdf}
%     \caption{Performance on ChatGPT-5 across rounds.}
%     \label{fig:ec_gpt}
% \end{figure*}

\subsection{Token Consumption in Language Emergence Process}
\label{sec:ec_costs}
Table \ref{tab:ec_token_cost} reports the token consumption of different schemes during the language emergence process. We observe that methods equipped with insights require substantially more tokens than their counterparts without insights, since reflection and summarization introduce additional reasoning and memory-conditioning overhead.
% Across all three LLMs, Dial2Lang consumes 97,743–118,574 tokens, which is higher than both EC-LLM and Dial2Lang w/o insight. 
Nevertheless, Dial2Lang consistently consumes fewer tokens than EC-LLM w/ insight, while achieving stronger language emergence performance. These results suggest that the additional token budget introduced by insights is justified by the improved coordination and more structured EL, and that Dial2Lang provides a better performance–efficiency trade-off than incorporating insights on top of predefined rule-based priors.

\begin{table}[]
    \centering
        \caption{Token consumption ($\downarrow$) in the language emergence process.}
        % \vspace{-0.5em}
        \scalebox{0.8}{
        \begin{tabular}{cccccc}
        % \centering
        \hline 
        \multirow{2}{*}{Model}  &\multicolumn{5}{c}{Scheme}\\
        \cline{2-6}
        &Dial2Lang  &EC-LLM &random &Dial2Lang w/o insight  &EC-LLM w/ insight  \\
        \hline
        Qwen3-max   &103276   &31533   &-  &23548   &111276\\
        Deepseek-V3 &118574   &35418   &-  &31787   &120271\\
        ChatGPT-5   &97743   &47536   &-  &32753   &113749\\
        \hline
        \end{tabular}
        }
        \label{tab:ec_token_cost}
\end{table}

\subsection{Performance under Different Alphabet Size}
\label{sec:ablation_alphabet_size}
\begin{figure*}
	\centering
    	\subfigure[Score ($\uparrow$)]{
    		\begin{minipage}[b]{0.23\textwidth}
    		\centering
       	 	\includegraphics[width=1\textwidth]{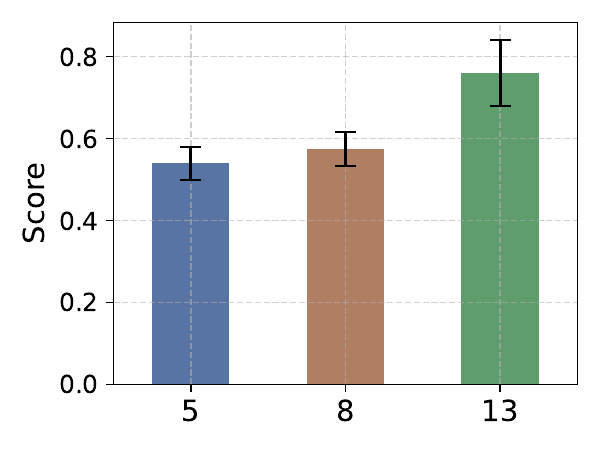}
    		\end{minipage}
    		% \label{fig:env1}
    	}
    	\subfigure[Topsim ($\uparrow$)]{
    		\begin{minipage}[b]{0.23\textwidth}
    		\centering
   		 	\includegraphics[width=1\textwidth]{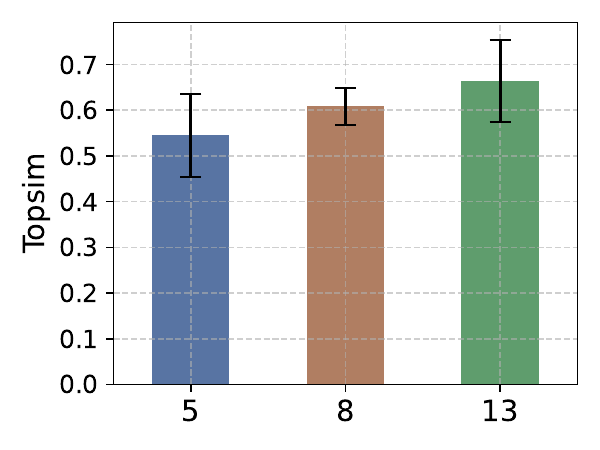}
    		\end{minipage}
    		% \label{fig:env2}
    	}
        \subfigure[Homonymy ($\downarrow$)]{
    		\begin{minipage}[b]{0.23\textwidth}
    		\centering
   		 	\includegraphics[width=1\textwidth]{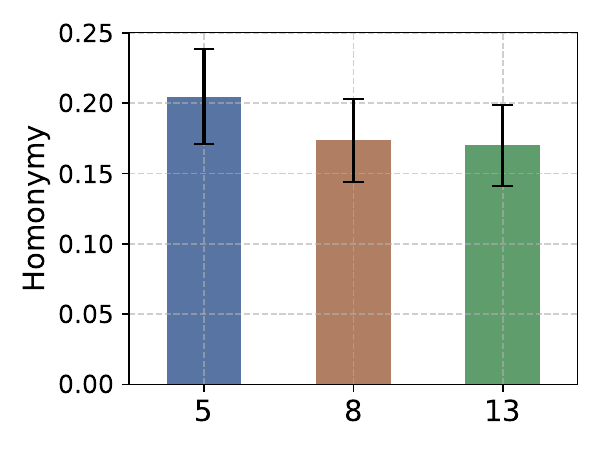}
    		\end{minipage}
    		% \label{fig:env2}
    	}
        \subfigure[Synonymy ($\downarrow$)]{
    		\begin{minipage}[b]{0.23\textwidth}
    		\centering
   		 	\includegraphics[width=1\textwidth]{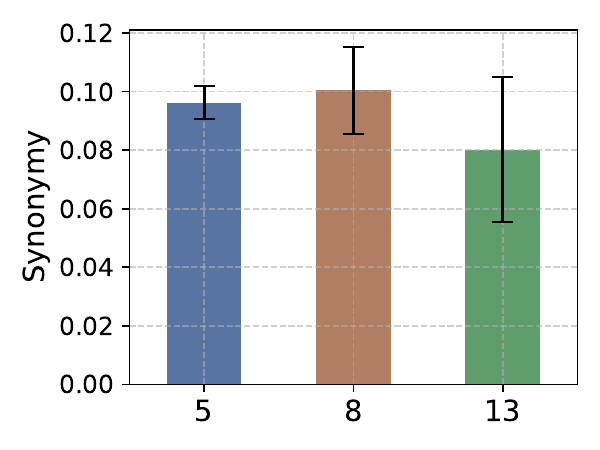}
    		\end{minipage}
    		% \label{fig:env2}
    	}
	\caption{Performance under different alphabet size. Here, the speaker and listener are both powered by Qwen3-max.}
    \label{fig:varying_alphabet_size}
\end{figure*}

In Fig. \ref{fig:varying_alphabet_size}, we examine the effect of alphabet size on performance. 
We observe substantial performance degradation when the alphabet is small. For example, reducing the alphabet size to five leads to a 22\% drop in score, accompanied by poorer linguistic structure and consistency, as reflected by lower Topsim and higher homonymy and synonymy. This observation is consistent with \citet{tao2024scaling, yaolinking}, indicating that a larger alphabet leads to greater expressive capacity.

\subsection{Performance under Different Meaning Space}
\label{sec:ablation_meaning_space}
Table \ref{tab:varying_mearning_space} presents the performance of Dial2Lang under different meaning space sizes. We observe that Dial2Lang's performance remains largely stable as the size of the meaning space varies. Notably, even when $K=5, n_i=10$ (i.e., a meaning space of $5^{10}$), Dial2Lang performs well. These results indicate that Dial2Lang can form languages with substantial generalization even with extremely limited interaction budgets.

\begin{table}[]
    \centering
    \caption{Score ($\uparrow$) under different meaning space. Here, the speaker and listener are powered by the same model.}
    
    \scalebox{0.8}{
    \begin{tabular}{cccc}
   \hline
        Model  & \makecell{$K=3,$ \\ $|\mathcal{A}_i|=4$} 
      & \makecell{$K=4,$ \\ $|\mathcal{A}_i|=5$} 
      & \makecell{$K=5,$ \\ $|\mathcal{A}_i|=10$} \\
\hline
        Qwen3-max    &$0.77_{\pm 0.08}$   &$0.74_{\pm 0.06}$   &$0.76_{\pm 0.07}$   \\
        Deepseek-V3    &$0.84_{\pm 0.11}$   &$0.85_{\pm 0.09}$   &$0.80_{\pm 0.08}$   \\
        
        ChatGPT-5 &$0.89_{\pm 0.05}$   &$0.91_{\pm 0.05}$   &$0.86_{\pm 0.04}$   \\
        \hline
          
    \end{tabular}
    }
    
    \label{tab:varying_mearning_space}
\end{table}

\begin{table}[htp!]
    \centering
    \caption{Score ($\uparrow$) when the speaker and listener are different models. \colorbox{myblue}{Blue} marks the best-performing speaker–listener model configuration under the same speaker.}
    \scalebox{0.8}{
    \begin{tabular}{cccc}
    \hline
    \multirow{2}*{Speaker}    &\multicolumn{3}{c}{Listener}\\

    \cline{2-4}
    &Qwen3-max   &Deepseek-V3    &ChatGPT-5    \\
    \hline
    Qwen3-max    &\cellcolor{myblue}{$0.76_{\pm 0.08}$}  &$0.72_{\pm 0.13}$  &$0.75_{\pm 0.09}$ \\
    
    Deepseek-V3 &$0.79_{\pm 0.07}$  &\cellcolor{myblue}{$0.83_{\pm 0.06}$}  &$0.78_{\pm 0.11}$   \\

    ChatGPT-5 &$0.85_{\pm 0.12}$  &$0.84_{\pm 0.09}$  &\cellcolor{myblue}{$0.88_{\pm 0.07}$}  \\
    \hline
    
    \end{tabular}
    }
    \label{tab:ec_with_different_model}
    % \vspace{-1em}
\end{table}

\subsection{Speaker and Listener with Identical Models Tend to Achieve Higher Score}
Table \ref{tab:ec_with_different_model} reports the scores when the speaker and listener are implemented with different models, showing that performance is generally higher when both agents use the same model. This phenomenon can be attributed to model-specific inductive biases shared between the speaker and the listener, as also noted in \citet{rytting2021leveraging, si2023measuring}. 
% When both players use the same underlying model, they exhibit similar preferences in tokenization, symbol composition, and the interpretation of contextual cues. Consequently, messages generated by the speaker are more likely to align with the listener’s internal expectations, reducing ambiguity.
Nevertheless, we emphasize that the performance gap remains relatively small, with a maximum difference of 5\%. This suggests that the EL is not tightly coupled to model-specific representations; instead, it primarily relies on linguistic knowledge derived from memory and generalizes across different model instantiations.

\subsection{Impact of Different Memory Retrieval Strategies on Language Emergence Performance}

\begin{figure}
    \centering
    \includegraphics[width=0.6\linewidth]{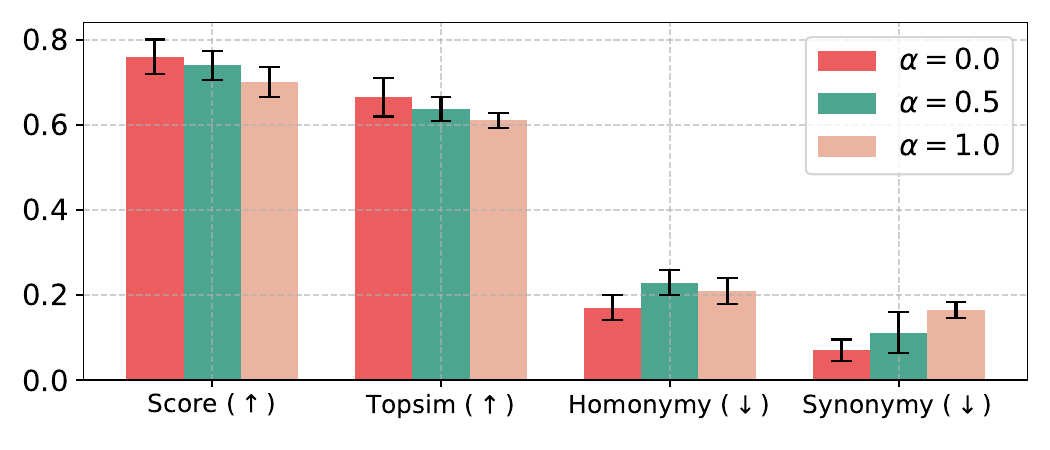}
    \caption{Language emergence performance on Qwen3-max with varying values of $\alpha$.}
    \label{fig:memory_retrieval}
    % \vspace{-1em}
\end{figure}

Following prior work \citep{wang2025leveraging, zhang2025bridging, park2023generative}, we introduce the following score function for the speaker and listener, respectively, to perform record retrieval during the $t$-th interaction:
\begin{equation}
f^{spk}(o_t^{spk},d_i^{spk},\alpha)=\alpha \times \underbrace{dist(o_t^{spk},o_i^{spk})}_{relevance}+(1-\alpha) \times \underbrace{\frac{t-i}{t-1}}_{recency},
\end{equation}
\begin{equation}
f^{lst}(m_t,d_i^{lst},\alpha)=\alpha \times \underbrace{dist(m_t,m_i)}_{relevance}+(1-\alpha) \times \underbrace{\frac{t-i}{t-1}}_{recency},
\end{equation}
where relevance measures the semantic relatedness between a record and the current observation/message, and recency favors recently created records. The parameter $\alpha \in [0,1]$ balances the contributions of these two components.
We adopt the cosine similarity formula to compute relevance.
The top-$10$ records with the highest scores are selected for message generation or interpretation. 
% The detailed formulations of relevance and recency for both the speaker and the listener are provided in Appendix x.
For insights, we simply retain the insight from the most recent round. 
% The resulting language memories, $\widetilde{\mathcal{M}}_t^{spk}=\{ \widetilde{\mathcal{D}}^{spk}, z_{k-1}^{spk} \}$ and $\widetilde{\mathcal{M}}_t^{lst}=\{ \widetilde{\mathcal{D}}^{lst}, z_{k-1}^{lst} \}$, are then provided to the speaker and listener, respectively, to support message generation and interpretation. Here, where $\widetilde{\mathcal{D}}^{spk}$ and $\widetilde{\mathcal{D}}^{lst}$ denote the sets of records retrieved by the speaker and the listener, respectively.
% We empirically demonstrate that such designs achieve performance comparable to using the full memory while substantially reducing the context length, as shown in Appendix \ref{sec:full&latest_memory}.
% \subsection{Comparison with Full Memory Utilization Schemes in the Language Emergence Process}
Fig. \ref{fig:memory_retrieval} reports the language emergence performance of Dial2Lang under different values of $\alpha$. The results show that Dial2Lang performs best when $\alpha=0$, i.e., when retrieval relies solely on recency.
We attribute this phenomenon to the instability of early-stage language conventions. Early records may contain provisional symbol usages or expression rules that are later revised or discarded. Although such records can be semantically relevant to the current task, their associated linguistic forms may no longer align with the evolving communication protocol. Thus, we set $\alpha=0$ as the default in Dial2Lang.

\noindent

% \textbf{During record retrieval, recently formed records often provide greater utility than earlier records that may be more semantically relevant.} 

\label{sec:retrieval_variant}
Table \ref{tab:retrieval&full} compares the performance and cost of using the full memory versus only the most recent round of memory during the language emergence phase. The results show that relying solely on the latest memory achieves scores comparable to those obtained with full memory, while substantially reducing token consumption by approximately $1.8-2.0\times$. These findings indicate that recent records and insights already capture the critical linguistic knowledge, thereby validating the design choices of our approach.

\begin{table}[]
    \centering
   \caption{Performance comparison with full memory usage schemes during language emergence. Here, the speaker and listener are powered by the same model.}
    \scalebox{0.8}{
    \begin{tabular}{cccc}
    \hline 
        Scheme  &Model   &Score ($\uparrow$)   &Token  ($\downarrow$)\\
        % Consumption
        \hline
        
        \multirow{3}*{\makecell{Only the latest\\round memory}} &Qwen3-max   &$0.76_{\pm 0.08}$  &103276\\

        &Deepseek-V3    &$0.83_{\pm 0.06}$  &118574\\

        &ChatGPT-5  &$0.88_{\pm 0.07}$  &97743\\
        
        \hline

        \multirow{3}*{\makecell{Full\\memory}} &Qwen3-max   &$0.74_{\pm 0.12}$  &306461\\

        &Deepseek-V3    &$0.86_{\pm 0.09}$  &336205\\

        &ChatGPT-5  &$0.84_{\pm 0.08}$  &291380\\
        
        \hline
          
    \end{tabular}
    }
     
    \label{tab:retrieval&full}
\end{table}

\subsection{Impact of Different Transferable Linguistic Knowledge Construction Methods on Language Transfer Performance}
\begin{figure}[htp!]
    \centering
    \hspace{-0.5em}
    	\subfigure[Score ($\uparrow$)]{
    		\begin{minipage}[b]{0.275\textwidth}
    		\centering
       	 	\includegraphics[width=1.06\textwidth]{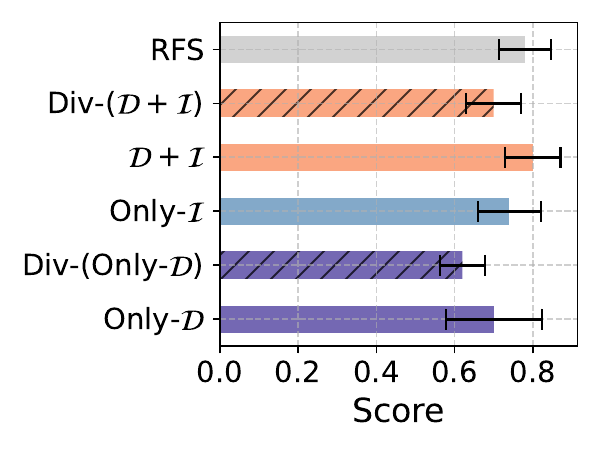}
    		\end{minipage}
    		\label{fig:transfer_variant_success}
    	}
        \hspace{-0.5em}
    	\subfigure[Topsim ($\uparrow$)]{
    		\begin{minipage}[b]{0.275\textwidth}
    		\centering
   		 	\includegraphics[width=1.06\textwidth]{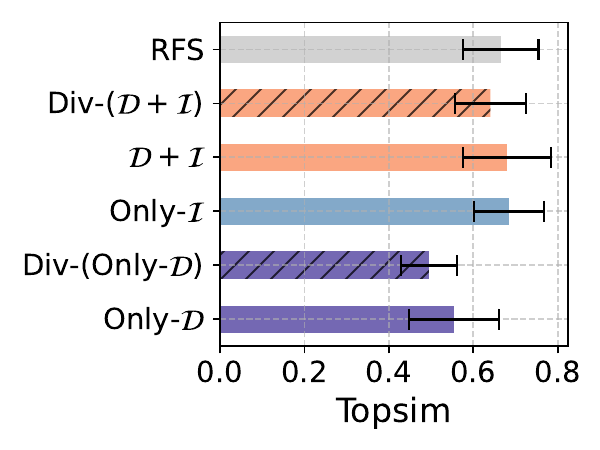}
    		\end{minipage}
    		\label{fig:transfer_variant_topsim}
    	}
    % \vspace{-1em}
    \caption{Language transfer performance with variant transferable linguistic knowledge construction methods. We report results on Qwen3-max$\rightarrow$Qwen3-max.}
    % \vspace{-1em}
    \label{fig:transfer_variant}
\end{figure}

To validate the design of the demonstration set in the transferable linguistic knowledge employed by Dial2Lang,
we introduce a variant that constructs the demonstration set by explicitly maximizing semantic diversity, denoted as ${max}_{\mathcal{D}^x \subseteq \mathcal{D}_t^x} \sum_{i<j,d_i^x,d_j^x \in \mathcal{D}}dist(o_i^x,o_j^x), x \in \{spk,lst\}$, where $dist(\cdot,\cdot)$ measures the semantic distance between two objects. We implement this strategy using k-DPPs \citep{kulesza2011k}, and the corresponding methods are referred to as Div-(Only-$\mathcal{D}$) and Div-($\mathcal{D}+\mathcal{I}$).
Fig. \ref{fig:transfer_variant} reports the performance of the variant transferable linguistic knowledge construction methods introduced in Section \ref{sec:transfer_variant_description}. We observe that the semantic-diversity–maximizing strategy performs worse than the simple approach of selecting the most recent records. Consistent with the analysis in Appendix \ref{sec:retrieval_variant}, we attribute this to the fact that temporally closer records tend to contain more stable and consistent linguistic conventions.
\label{sec:transfer_variant}

\subsection{Language Transfer Performance Results}
\label{sec:appendix_cross_transfer_large}
Table \ref{tab:cross_transfer_large} presents the performance of different language transfer schemes between models with strong capability. We observe that, across most model configurations, the $\mathcal{D}+\mathcal{I}$ scheme consistently achieves the best performance, while the Only-$\mathcal{D}$ scheme performs the worst. These results confirm that the high-level, abstract linguistic information encoded in insights facilitates more effective message generation and interpretation.

\begin{table*}[]
    \centering
    \caption{Score ($\uparrow$) when transferring a learned language to high-capacity models. \colorbox{myblue}{Blue} marks the best-performing transfer scheme for each fixed original–new pairs.}
    \scalebox{0.725}{
    \begin{tabular}{cccccccccc}
    \hline
    \multirow{3}*{\makecell{Original\\Speaker \& Listener}}   &\multicolumn{9}{c}{New Speaker \& Listener}\\
    
    \cmidrule(lr){2-10}
    
    &\multicolumn{3}{c}{Qwen3-max}   &\multicolumn{3}{c}{Deepseek-V3}  &\multicolumn{3}{c}{ChatGPT-5}\\
    
    % \cline{2-10}
    \cmidrule(lr){2-4}
    \cmidrule(lr){5-7}
    \cmidrule(lr){8-10}
    
    &Only-$\mathcal{D}$   &Only-$\mathcal{I}$    &$\mathcal{D}+\mathcal{I}$    &Only-$\mathcal{D}$   &Only-$\mathcal{I}$    &$\mathcal{D}+\mathcal{I}$    &Only-$\mathcal{D}$   &Only-$\mathcal{I}$    &$\mathcal{D}+\mathcal{I}$\\
    
    \cmidrule(lr){1-1}
    \cmidrule(lr){2-4}
    \cmidrule(lr){5-7}
    \cmidrule(lr){8-10}
    
    % \hline
    Qwen3-max    &{$0.70_{\pm 0.12}$}  &$0.74_{\pm 0.08}$  &\cellcolor{myblue}{$0.80_{\pm 0.07}$}  
    
    &{$0.72_{\pm 0.05}$}  &\cellcolor{myblue}{$0.76_{\pm 0.09}$}  &$0.75_{\pm 0.10}$
    
    &$0.73_{\pm 0.07}$  &$0.75_{\pm 0.11}$  &\cellcolor{myblue}{$0.79_{\pm 0.06}$}
    \\
    % \hline
    
    Deepseek-V3 &$0.73_{\pm 0.08}$  &{$0.72_{\pm 0.05}$}  &\cellcolor{myblue}{$0.79_{\pm 0.07}$}
    
    &$0.78_{\pm 0.08}$  &$0.77_{\pm 0.06}$  &\cellcolor{myblue}{$0.85_{\pm 0.09}$}
    
    &{$0.76_{\pm 0.11}$}  &$0.79_{\pm 0.06}$  &\cellcolor{myblue}{$0.86_{\pm 0.10}$}\\
    
    % \hline

    ChatGPT-5 &$0.78_{\pm 0.12}$  &$0.82_{\pm 0.07}$  &\cellcolor{myblue}{$0.87_{\pm 0.08}$}
    
    &{$0.80_{\pm 0.09}$}  &$0.87_{\pm 0.08}$  &\cellcolor{myblue}{$0.91_{\pm 0.05}$}  
    
    &{$0.83_{\pm 0.09}$}  &$0.85_{\pm 0.10}$  &\cellcolor{myblue}{$0.92_{\pm 0.03}$}\\
    \hline
    
    \end{tabular}
    }
    
    \label{tab:cross_transfer_large}
    
\end{table*}

% \subsection{When transferring the learned language to smaller, less capable models, the Only-D strategy proves to be the most effective.}
Table \ref{tab:cross_transfer_small} reports the results of transferring the learned language to less capable models. We find that, across all settings, the only-$\mathcal{D}$ strategy consistently achieves the best performance, improving the score by 15-42\% compared to the other two alternatives. These findings suggest that insights, which encode high-level abstract information, generally require models with sufficient capacity to be effectively understood. 
Therefore, different language transfer strategies should be adopted for models with varying capabilities.

\begin{table*}[htp!]
    \centering
    \caption{Score ($\uparrow$) when transferring a learned language to less capable models.
    % Here, the speaker and listener are instantiated using the same model. 
    \colorbox{myblue}{Blue} marks the best-performing transfer scheme for each fixed original–new pairs.}
    \scalebox{0.725}{
    \begin{tabular}{cccccccccc}
    \hline
    \multirow{3}*{\makecell{Original\\Speaker \& Listener}}   &\multicolumn{9}{c}{New Speaker \& Listener}\\
    
    \cmidrule(lr){2-10}
    
    &\multicolumn{3}{c}{Qwen2.5:14b}   &\multicolumn{3}{c}{Deepseek-r1:8b}  &\multicolumn{3}{c}{gpt-oss:20b}\\
    % \cline{2-10}
    \cmidrule(lr){2-4}
    \cmidrule(lr){5-7}
    \cmidrule(lr){8-10}
    
    &Only-$\mathcal{D}$   &Only-$\mathcal{I}$    &$\mathcal{D}+\mathcal{I}$    &Only-$\mathcal{D}$   &Only-$\mathcal{I}$    &$\mathcal{D}+\mathcal{I}$    &Only-$\mathcal{D}$   &Only-$\mathcal{I}$    &$\mathcal{D}+\mathcal{I}$\\
    
    \cmidrule(lr){1-1}
    \cmidrule(lr){2-4}
    \cmidrule(lr){5-7}
    \cmidrule(lr){8-10}
    
    Qwen3-max    &\cellcolor{myblue}{$0.64_{\pm 0.09}$}  &$0.52_{\pm 0.05}$  &$0.54_{\pm 0.09}$
    
    &\cellcolor{myblue}{$0.52_{\pm 0.08}$}  &$0.43_{\pm 0.08}$  &$0.39_{\pm 0.07}$

    &\cellcolor{myblue}{$0.68_{\pm 0.06}$}  &$0.54_{\pm 0.08}$  &$0.59_{\pm 0.07}$
    \\
    % \hline

    Deepseek-V3 &\cellcolor{myblue}{$0.65_{\pm 0.11}$}  &{$0.49_{\pm 0.08}$}  &$0.53_{\pm 0.07}$ 
    
    &\cellcolor{myblue}{$0.47_{\pm 0.09}$}  &$0.38_{\pm 0.08}$  &{$0.33_{\pm 0.09}$}
    
    &\cellcolor{myblue}{$0.69_{\pm 0.07}$}  &$0.55_{\pm 0.09}$  &{$0.57_{\pm 0.10}$}\\
    % \hline

    ChatGPT-5 &\cellcolor{myblue}{$0.69_{\pm 0.11}$}  &$0.54_{\pm 0.09}$  &{$0.56_{\pm 0.05}$}  
    
    &\cellcolor{myblue}{$0.48_{\pm 0.08}$}  &{$0.37_{\pm 0.07}$}  &$0.34_{\pm 0.06}$
    
    &\cellcolor{myblue}{$0.74_{\pm 0.05}$}  &$0.57_{\pm 0.09}$  &{$0.62_{\pm 0.07}$}\\
    \hline
    
    \end{tabular}
    }
    
    \label{tab:cross_transfer_small}
    
\end{table*}

% \begin{figure}
%     \centering
%     \includegraphics[width=0.95\linewidth]{fig/transfer_scheme_Success_Rate.pdf}
%     \caption{Caption}
%     \label{fig:placeholder}
% \end{figure}

% \begin{figure}
%     \centering
%     \includegraphics[width=0.98\linewidth]{fig/ngram_distribution_n_2_.pdf}
%     \caption{2-gram distribution}
%     \label{fig:placeholder}
% \end{figure}
% \begin{figure}
%     \centering
%     \includegraphics[width=0.98\linewidth]{fig/ngram_distribution_n_3_.pdf}
%     \caption{3-gram distribution}
%     \label{fig:placeholder}
% \end{figure}
% \begin{figure}
%     \centering
%     \includegraphics[width=0.98\linewidth]{fig/ngram_distribution_n_4_.pdf}
%     \caption{4-gram distribution}
%     \label{fig:placeholder}
% \end{figure}

\subsection{Analysis of Changes After Language Transfer}
\label{sec:change_after_transfer}
To examine how the language changes after transfer, we present the same target objects to both the original and new speakers and record the messages they generate. 
Here, we use the Qwen family of models as an example, with the original speaker powered by Qwen3-max and the Only-$\mathcal{D}$ transfer strategy applied.
Table \ref{tab:example_after_transfer} provides several examples of the generated messages. We observe that the messages generated by the new speaker are highly similar to those of the original speaker, and in some cases are identical (e.g., "neliko", "pemako").
% , indicating that the language undergoes only minimal changes after transfer.
Moreover, when the new speaker is powered by Qwen3-max, the generated messages are closer to the original language at the character level than those produced by Qwen2.5:14b (normed edit distance 0.17 vs. 0.23). This suggests that models with stronger capabilities can more accurately reconstruct the original character combinations and structural patterns of the language, enabling high-fidelity reuse of the original linguistic form.

\begin{figure*}[htp!]
	\centering
    	\subfigure[2-gram]{
    		\begin{minipage}[b]{0.31\textwidth}
    		\centering
       	 	\includegraphics[width=1\textwidth]{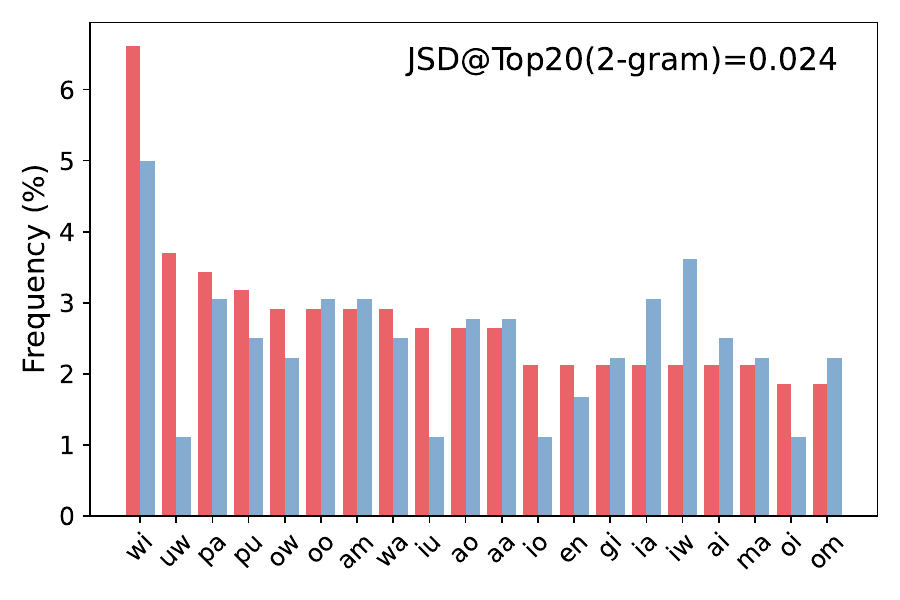}
    		\end{minipage}
    		% \label{fig:env1}
    	}
    	\subfigure[3-gram]{
    		\begin{minipage}[b]{0.31\textwidth}
    		\centering
   		 	\includegraphics[width=1\textwidth]{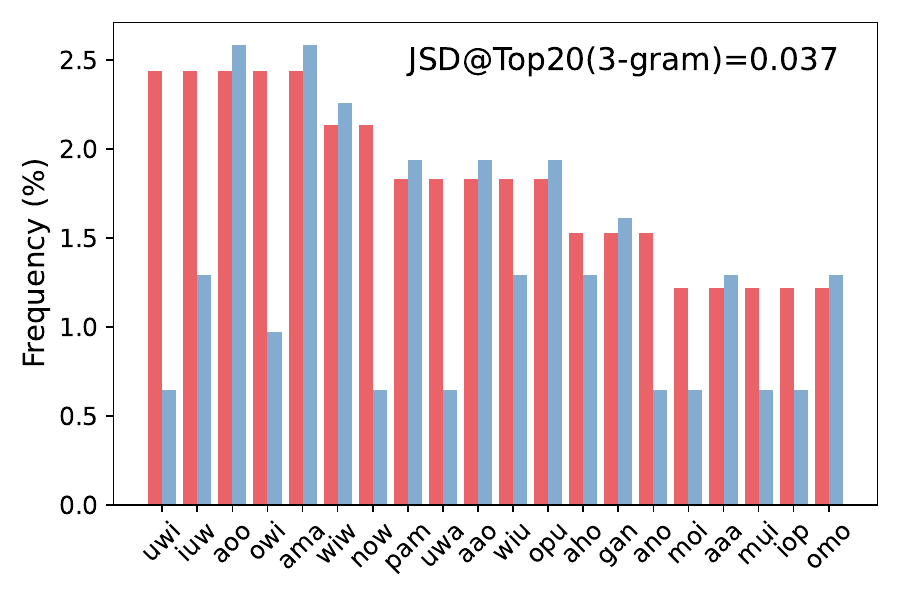}
    		\end{minipage}
    		% \label{fig:env2}
    	}
        \subfigure[4-gram]{
    		\begin{minipage}[b]{0.31\textwidth}
    		\centering
   		 	\includegraphics[width=1\textwidth]{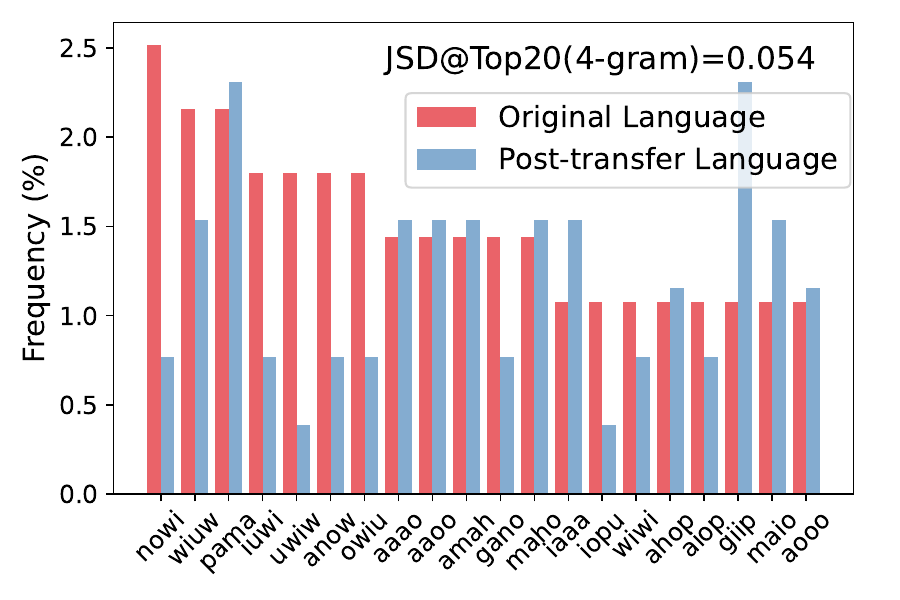}
    		\end{minipage}
    		% \label{fig:env2}
    	}
	\caption{Distribution of the most frequent vocabularies (represented by n-grams) before and after transfer. We report the results on Qwen3-max$\rightarrow$Qwen3-max.}
    \label{fig:ngram_distribution}
\end{figure*}

Furthermore, Fig. \ref{fig:ngram_distribution} presents the distribution of the 20 most frequently used vocabularies (represented as n-grams) before and after transfer. We observe that the post-transfer language remains highly consistent with the original language in terms of common vocabulary usage, with a very small JSD between the two distributions. These results indicate that the language undergoes only minimal changes after transfer.

\begin{table*}[htp!]
\centering
\caption{Examples of generated messages before and after language transfer. The original speaker is powered by Qwen3-max, and the Only-$\mathcal{D}$ transfer strategy is applied.}
\scalebox{0.7}{
    \begin{tabular}{cccccccccccc}
    \hline
    \multicolumn{2}{c}{Original Speaker}       & pekuia   & pemako & peiukio & wamukiu & neiimoku & neliko & neiumo & nekemo & nekumo & wakuiiuu \\
    
    \cmidrule(lr){1-2}
    \cmidrule(lr){3-12}
    
    \multirow{2}*{\makecell{New\\Speaker}}  &Qwen2.5:14b    & pekkuwi  & pameko & peikuo  & wamukuu & nekiouu  & neliko & pebumei& nekemo & nekuko & wakauiu  \\
    &Qwen3-max & pekuii   & pemako & peiuko  & wamukiu & nemiku   & neliko & nemaku & nemeko & nekuku & wakakiu  \\
    \hline
    \end{tabular}
}

\label{tab:example_after_transfer}
\end{table*}

\begin{table}[]
    \centering
    \caption{Language emergence performance varies with the number of rounds. We report results on Qwen3-max$\rightarrow$Qwen3-max.}
    
    \scalebox{0.8}{
    \begin{tabular}{ccccc}
   \hline
        \multirow{2}{*}{Metric}  &\multicolumn{4}{c}{Number of rounds ($\frac{50}{T}$)}\\
        \cline{2-5}
        &1  &2  &5  &10\\

        \hline
        Score ($\uparrow$)    &$0.43_{\pm 0.05}$   &$0.72_{\pm 0.04}$   &$0.76_{\pm 0.08}$   &$0.64_{\pm 0.08}$   \\
        Topsim ($\uparrow$)    &$0.58_{\pm 0.07}$   &$0.62_{\pm 0.08}$   &$0.66_{\pm 0.09}$   &$0.69_{\pm 0.05}$\\
        \hline
          
    \end{tabular}
    }
    
    \label{tab:varying_T}
\end{table}

\subsection{Impact of the Number of Rounds on Language Emergence Performance}
\label{sec:ablation_T}
Table \ref{tab:varying_T} reports the language emergence performance under different number of rounds. 
% For fairness, we fix the total number of interactions at 50 and vary $T$ by changing the number of rounds. 
The results show that TopSim increases as the number of rounds grows, whereas the task score first improves and then declines. This suggests that, under a fixed interaction budget, more frequent insight generation by the speaker and listener does not necessarily lead to better performance. A likely explanation is that increasing the number of rounds reduces the number of examples observed in each round. Consequently, the agents may adjust their utterances based on limited and incidental evidence, making their communication protocol less stable and weakening coordination.

\begin{figure}[htp!]
    \centering
    \hspace{-0.5em}
    	\subfigure[Score ($\uparrow$)]{
    		\begin{minipage}[b]{0.275\textwidth}
    		\centering
       	 	\includegraphics[width=1.06\textwidth]{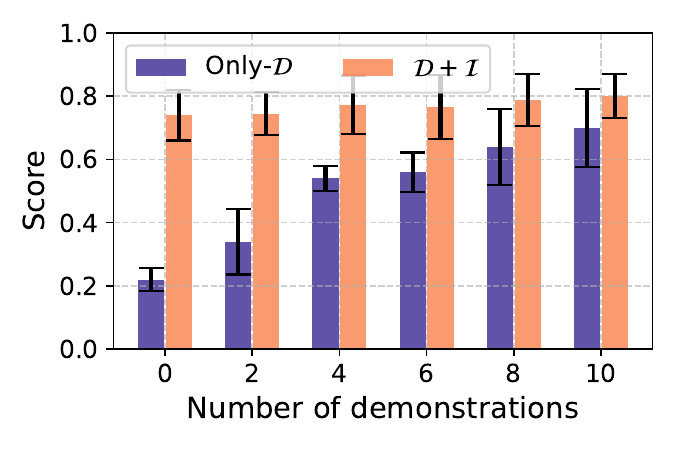}
    		\end{minipage}
    		\label{fig:varying_dialogue_success_rate}
    	}
        \hspace{-0.5em}
    	\subfigure[Topsim ($\uparrow$)]{
    		\begin{minipage}[b]{0.275\textwidth}
    		\centering
   		 	\includegraphics[width=1.06\textwidth]{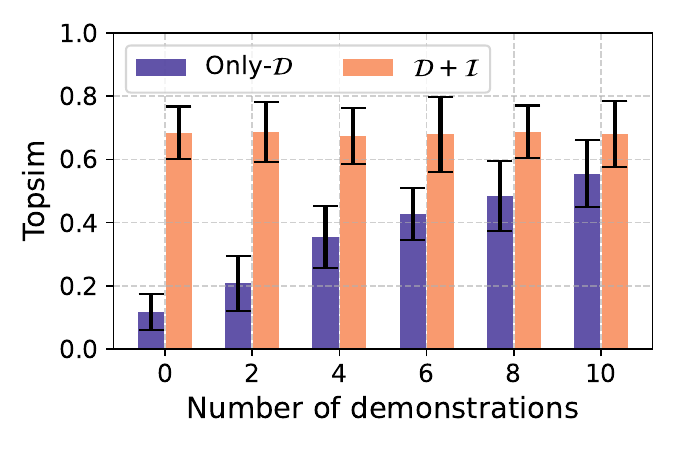}
    		\end{minipage}
    		\label{fig:varying_dialogue_topsim}
    	}
    % \vspace{-1em}
    \caption{Language transfer performance varies with the number of demonstrations. We report results on Qwen3-max$\rightarrow$Qwen3-max.}
    % \vspace{-1em}
    \label{fig:varying_dialogue}
\end{figure}

\subsection{Impact of Different Values of $l$ on Language Transfer Performance}
\label{sec:ablation_l}
Fig. \ref{fig:varying_dialogue} shows how language transfer performance varies with the number of demonstrations, namely $l$.
We observe that, under the Only-$\mathcal{D}$ setting, both score and Topsim improve monotonically as more demonstrations are provided, indicating that additional demonstrations provide increasingly informative grounding for the new agents. In contrast, for the $\mathcal{D}+\mathcal{I}$ scheme, the performance gains from increased demonstrations are relatively limited, suggesting that insights already encode sufficient language-relevant information.

\begin{table}
\centering
\caption{Attributes and their corresponding messages in the language emergence process.}
\scalebox{0.8}{
\begin{tabular}{cccccc}
\hline
\multicolumn{5}{c}{Attributes}  &\multirow{2}*{Message}\\
\cline{1-5}
shape    & color  & size        & amount & direction &          \\
\hline
triangle & black  & small       & 5      & right     & kimoianhe    \\
square   & red    & large       & 3      & left      & komomapime   \\
square   & blue   & middle      & 5      & down      & komowaau     \\
triangle & red    & huge  & 5      & up        & kimowanpu    \\
triangle & red    & large       & 2      & up        & kimomapu     \\
sphere   & blue   & tiny        & 4      & up        & poiuwapi     \\
sphere   & red    & tiny        & 1      & up        & poiuwahu     \\
circle   & orange & large       & 3      & down      & gamemapuae   \\
circle   & orange & tiny        & 5      & right     & gamewapi     \\
square   & green  & huge  & 2      & up        & komowanpu    \\
\hline
\end{tabular}
}

\label{tab:examples}
\end{table}

\begin{table*}
    \centering
    \caption{A case from the language emergence process in the referential game.}
    \small
    % \scalebox{0.8}{
    \begin{tabularx}{\textwidth}{X}
    \hline
    Dialogue record\\
    \hline
    \{target object: \{shape: sphere, color: orange, size: large, amount: 3, direction: center\}, message: limpleni, feedback: 0\},   \par
    \{target object: \{shape: eclipse, color: blue, size: large, amount: 2, direction: down\}, message: munplalunk, feedback: 1\},   \par
    \{target object: \{shape: triangle, color: green, size: middle, amount: 4, direction: right\}, message: kamploli, feedback: 0\},   \par
    \{target object: \{shape: square, color: red, size: tiny, amount: 4, direction: left\}, message: himplenk, feedback: 1\},   \par
    \{target object: \{shape: square, color: black, size: middle, amount: 5, direction: down\}, message: himplokunk, feedback: 1\},   \par
    \{target object: \{shape: sphere, color: blue, size: huge, amount: 2, direction: left\}, message: limplenk, feedback: 0\},   \par
    \{target object: \{shape: circle, color: orange, size: middle, amount: 3, direction: left\}, message: gamploli, feedback: 0\},   \par
    \{target object: \{shape: triangle, color: red, size: huge, amount: 1, direction: down\}, message: kamploliunk, feedback: 1\},   \par
    \{target object: \{shape: triangle, color: red, size: small, amount: 2, direction: left\}, message: kamplenk, feedback: 1\},   \par
    \{target object: \{shape: eclipse, color: black, size: middle, amount: 1, direction: left\}, message: munploenk, feedback: 1\}\\
    
    \hline
    Speaker's reflection\\
    \hline
    To improve communication in the artificial language, we need to carefully analyze the results of the last round, identify patterns that led to misunderstandings, and refine our word-generation strategy. Below is a detailed breakdown:  \par 
    \textbf{Error Analysis} \par
    Misunderstood Words:  - limpleni:  feedback = 0   - Features: Sphere, orange, large, amount = 3, direction = center.   - Likely cause: The listener may have struggled to distinguish "sphere" from other shapes due to the lack of clear phonetic cues for "roundness." Additionally, "center" as a direction might not have been effectively encoded.  - kamploli:  feedback = 0   - Features: Triangle, green, middle, amount = 4, direction = right.   - Likely cause: The word "kamploli" overlaps with another word ("kamploli<unk>") that succeeded, which could confuse the listener. The vowel-consonant structure might also fail to clearly encode "triangle" or "right."  - limplenk:  feedback = 0   - Features: Sphere, blue, tremendous, amount = 2, direction = left.   - Likely cause: Similarity to "limpleni" (both start with "lim") may lead to confusion. The encoding of "tremendous" size might also be unclear.  - gamploli:  feedback = 0   - Features: Circle, orange, middle, amount = 3, direction = left.   - Likely cause: The word "gamploli" is very similar to "kamploli," which likely caused confusion about shape (circle vs. triangle) and color (orange vs. green).  \par
    % 2. Successful Words:  - munplalunk, himplenk, himplokunk, kamploli<unk>, kamplenk, munploenk:  feedback = 1.   - These words generally succeed because they seem to follow consistent patterns for specific features (e.g., "mun-" for eclipse, "kam-" for triangle, "-enk" for left). However, some overlap between words (e.g., "kamploli" vs. "gamploli") still poses risks.  3. Common Issues:  - Ambiguity in phonetic mapping: Some features (e.g., shape, size, direction) are not consistently mapped to distinct phonemes, leading to confusion.  - Word similarity: Overlapping structures (e.g., "kamploli" vs. "gamploli") make it hard for listeners to distinguish meanings.  - Direction encoding: Words like "limpleni" (center) and "limplenk" (left) fail to clearly encode direction, possibly due to inconsistent suffixes.   \par      
    \textbf{Pattern Suggestions}  \par
    To make the language more consistent and distinguishable, we can introduce clearer mappings between features and phonetic elements:  1. Shape Mapping:  - Use unique prefixes for each shape:  - Sphere: "lim-"  - Eclipse: "mun-"  - Triangle: "kam-"  - Square: "him-"  - Circle: "gam-"  2. Color Mapping:  - Assign distinct vowel sequences for each color:  - Orange: "-i-"  - Blue: "-u-"  - Green: "-o-"  - Red: "-a-"  - Black: "-e-"  3. Size Mapping:  - Encode size using consonant clusters:  - Tiny: "-nk"  - Small: "-pl"  - Middle: "-pl"  - Large: "-pl"  - Tremendous: "-lk"  4. Amount Mapping:  - Use numerical suffixes for clarity:  - 1: "-a"  - 2: "-e"  - 3: "-i"  - 4: "-o"  - 5: "-u"  5. Direction Mapping:  - Use final consonants to indicate direction:  - Center: "-n"  - Down: "-k"  - Right: "-l"  - Left: "-m"   \par    
    \textbf{Strategy for the Next Round}    \par
    1. Adopt Consistent Patterns:  - Ensure every feature (shape, color, size, amount, direction) has a unique and consistent phonetic representation. Avoid overlapping sounds between different features.  2. Reduce Word Similarity:  - Avoid creating words that differ by only one phoneme (e.g., "kamploli" vs. "gamploli"). This minimizes the risk of misinterpretation.  3. Test New Words Systematically:  - Generate new words based on the refined mappings and test them with the listener. For example:  - Sphere, orange, large, amount = 3, direction = center → limiplen  - Triangle, green, middle, amount = 4, direction = right → kamplolo  - Sphere, blue, tremendous, amount = 2, direction = left → limulkem  4. Monitor Feedback:  - After each round, analyze  feedback and adjust mappings if necessary. Focus on resolving any remaining ambiguities.  \\
    % \textbf{Proposed Words for the Next Round}  \par
    % Using the refined mappings, here are new words for the same concepts:  1. Sphere, orange, large, amount = 3, direction = center:   - Shape: "lim-", Color: "-i-", Size: "-pl", Amount: "-i", Direction: "-n" → limiplen  2. Triangle, green, middle, amount = 4, direction = right:   - Shape: "kam-", Color: "-o-", Size: "-pl", Amount: "-o", Direction: "-l" → kamplolo  3. Sphere, blue, tremendous, amount = 2, direction = left:   - Shape: "lim-", Color: "-u-", Size: "-lk", Amount: "-e", Direction: "-m" → limulkem  4. Circle, orange, middle, amount = 3, direction = left:   - Shape: "gam-", Color: "-i-", Size: "-pl", Amount: "-i", Direction: "-m" → gamplim   \par
    % \textbf{Conclusion}  By adopting a systematic and consistent mapping of features to phonetic elements, reducing word similarity, and testing new words iteratively, we can significantly improve  feedback. This approach ensures that each word is uniquely identifiable and minimizes ambiguity. \par
    % \textbf{Final Answer}   \par
    % Refined strategy includes consistent phonetic mappings for features, reduced word similarity, and iterative testing. Example new words: limiplen, kamplolo, limulkem, gamplim.\\

    \hline
    \end{tabularx}
    \label{tab:case_study}
\end{table*}

\begin{table*}[]
    \centering
    \small
    
    \begin{tabularx}{\textwidth}{X}
    \hline
    Listener's summarization\\
    \hline

    \textbf{Word Meaning Hypothesis Summary}    \par
    1. Word: limpleni  - Meaning Hypothesis: Refers to a large, orange sphere in the center.  - Confidence Level: Low  - Evidence:   - Failure: The word "limpleni" was used for a large, orange sphere in the center but resulted in communicative failure.  - Uncertainties:   - The failure might indicate that either the word doesn't refer to these features or there is some other nuance missing (e.g., direction or amount).       2. Word: munplalunk  - Meaning Hypothesis: Refers to two large, blue eclipses directed downwards.  - Confidence Level: High  - Evidence:   - Success: The word "munplalunk" correctly communicated the meaning of two large, blue eclipses pointing downwards.  - Uncertainties:   - None apparent; this interpretation seems solid based on the success.       3. Word: kamploli  - Meaning Hypothesis: Refers to triangles, possibly red ones, with various sizes and directions.  - Confidence Level: Medium  - Evidence:   - Failure: The first use of "kamploli" failed when referring to a middle-sized green triangle pointing right.  - Success: The second use succeeded when referring to a tremendous red triangle pointing down.  - Success: The third use succeeded when referring to a small red triangle pointing left.  - Uncertainties:   - It's unclear if "kamploli" refers specifically to red triangles or just triangles in general, as it succeeded twice with red triangles but failed once with a green one.       4. Word: himplenk  - Meaning Hypothesis: Refers to four tiny red squares directed left.  - Confidence Level: High  - Evidence:   - Success: The word "himplenk" correctly communicated the meaning of four tiny red squares pointing left.  - Uncertainties:   - None apparent; this interpretation seems solid based on the success.       5. Word: himplokunk  - Meaning Hypothesis: Refers to five middle-sized black squares directed downwards.  - Confidence Level: High  - Evidence:   - Success: The word "himplokunk" correctly communicated the meaning of five middle-sized black squares pointing downwards.  - Uncertainties:   - None apparent; this interpretation seems solid based on the success.       6. Word: limplenk  - Meaning Hypothesis: Refers to two tremendous blue spheres directed left.  - Confidence Level: Low  - Evidence:   - Failure: The word "limplenk" was used for two tremendous blue spheres directed left but resulted in communicative failure.  - Uncertainties:   - The failure might indicate that either the word doesn't refer to these features or there is some other nuance missing (e.g., size or direction).       7. Word: gamploli  - Meaning Hypothesis: Refers to three middle-sized orange circles directed left.  - Confidence Level: Low  - Evidence:   - Failure: The word "gamploli" was used for three middle-sized orange circles directed left but resulted in communicative failure.  - Uncertainties:   - The failure suggests that "gamploli" might not correspond to these features or there may be an additional feature that wasn’t accounted for.       8. Word: kamplenk  - Meaning Hypothesis: Refers to two small red triangles directed left.  - Confidence Level: High  - Evidence:   - Success: The word "kamplenk" correctly communicated the meaning of two small red triangles pointing left.  - Uncertainties:   - None apparent; this interpretation seems solid based on the success.       9. Word: munploenk  - Meaning Hypothesis: Refers to one middle-sized black eclipse directed left.  - Confidence Level: High  - Evidence:   - Success: The word "munploenk" correctly communicated the meaning of one middle-sized black eclipse pointing left.  - Uncertainties:   - None apparent; this interpretation seems solid based on the success. \par
    \textbf{General Observations}   \par
    Success vs. Failure Patterns: Words that led to successful communication tend to have more consistent features across trials, while those leading to failures often have inconsistent or conflicting features. - Color and Shape Consistency: Some words like "munplalunk," "himplenk," "himplokunk," and "munploenk" seem to encode specific combinations of color, shape, and sometimes direction reliably. - Ambiguity in Triangle Words: Words like "kamploli" and "kamplenk" suggest that triangles might be encoded differently depending on their color or size, but further testing is needed to clarify ambiguities.  Based on this analysis, I would focus on testing the ambiguous words again in different contexts to refine my understanding of their meanings.\\
    \hline
    \end{tabularx}
    % \caption{Caption}
    % \label{tab:placeholder}
\end{table*}

\subsection{Qualitative Examples}
\label{sec:examples}

Table \ref{tab:examples} includes a set of attribute combinations along with their corresponding messages. We note that the first four characters of the messages tend to encode shape information and remain consistent across instances (e.g., "kimo" encodes "triangle", while "poiu" encodes "sphere"). Besides, the suffix "wanpu" appears to indicate the combination of the "huge" and "up" attributes.

Table \ref{tab:case_study} presents a case from one round of the language emergence process. These data demonstrate how agents analyze records to acquire higher-level insights.

\section{Additional Results and Analysis on SwarmBench}

\begin{figure}[htp!]
    \centering
    	\subfigure[$t=0$]{
    		\begin{minipage}[b]{0.475\textwidth}
    		\centering
       	 	\includegraphics[width=1.06\textwidth]{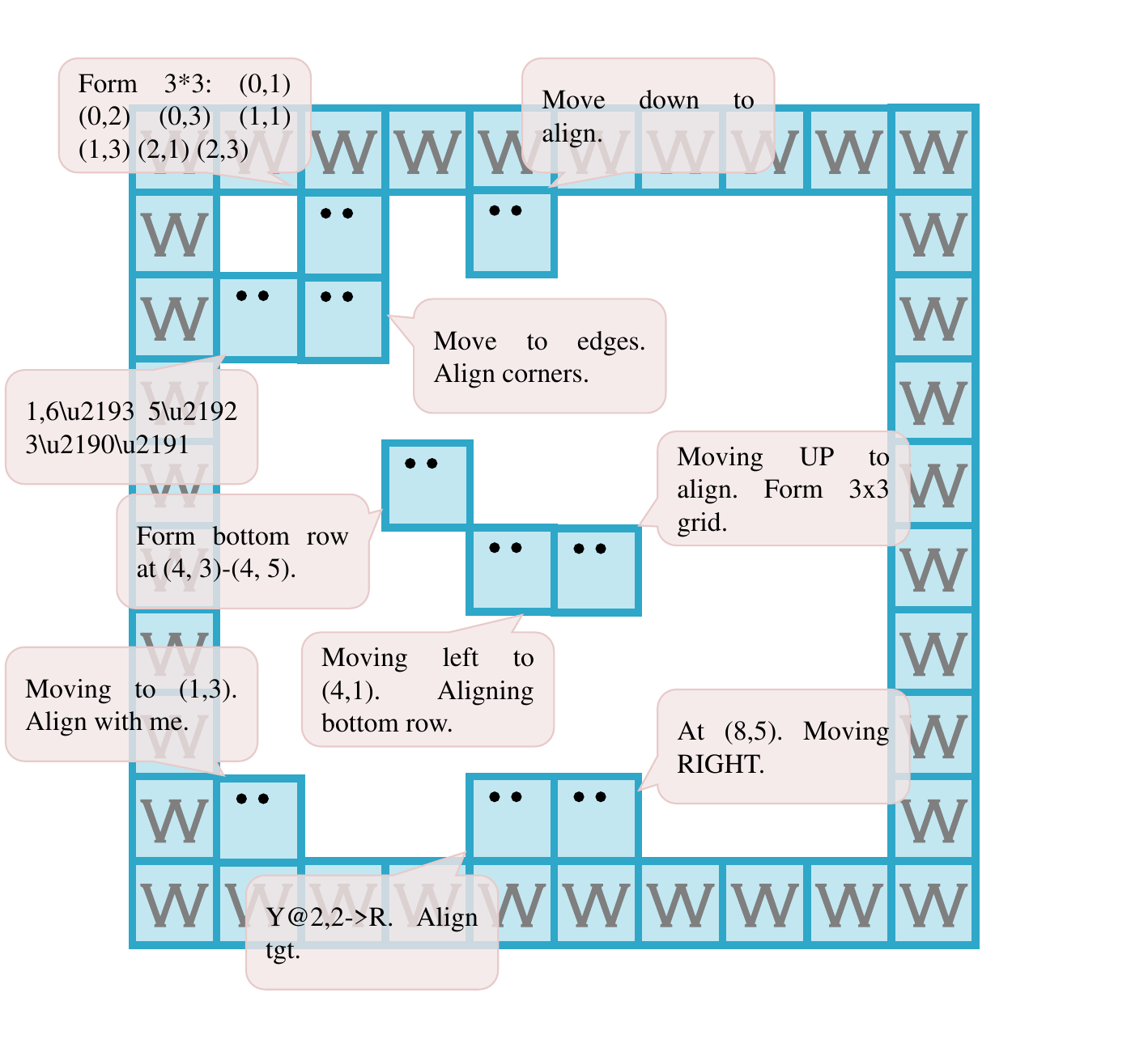}
    		\end{minipage}
    		\label{fig:swarmbench_0}
    	}
        % \hspace{2em}
    	\subfigure[$t=50$]{
    		\begin{minipage}[b]{0.475\textwidth}
    		\centering
   		 	\includegraphics[width=1.06\textwidth]{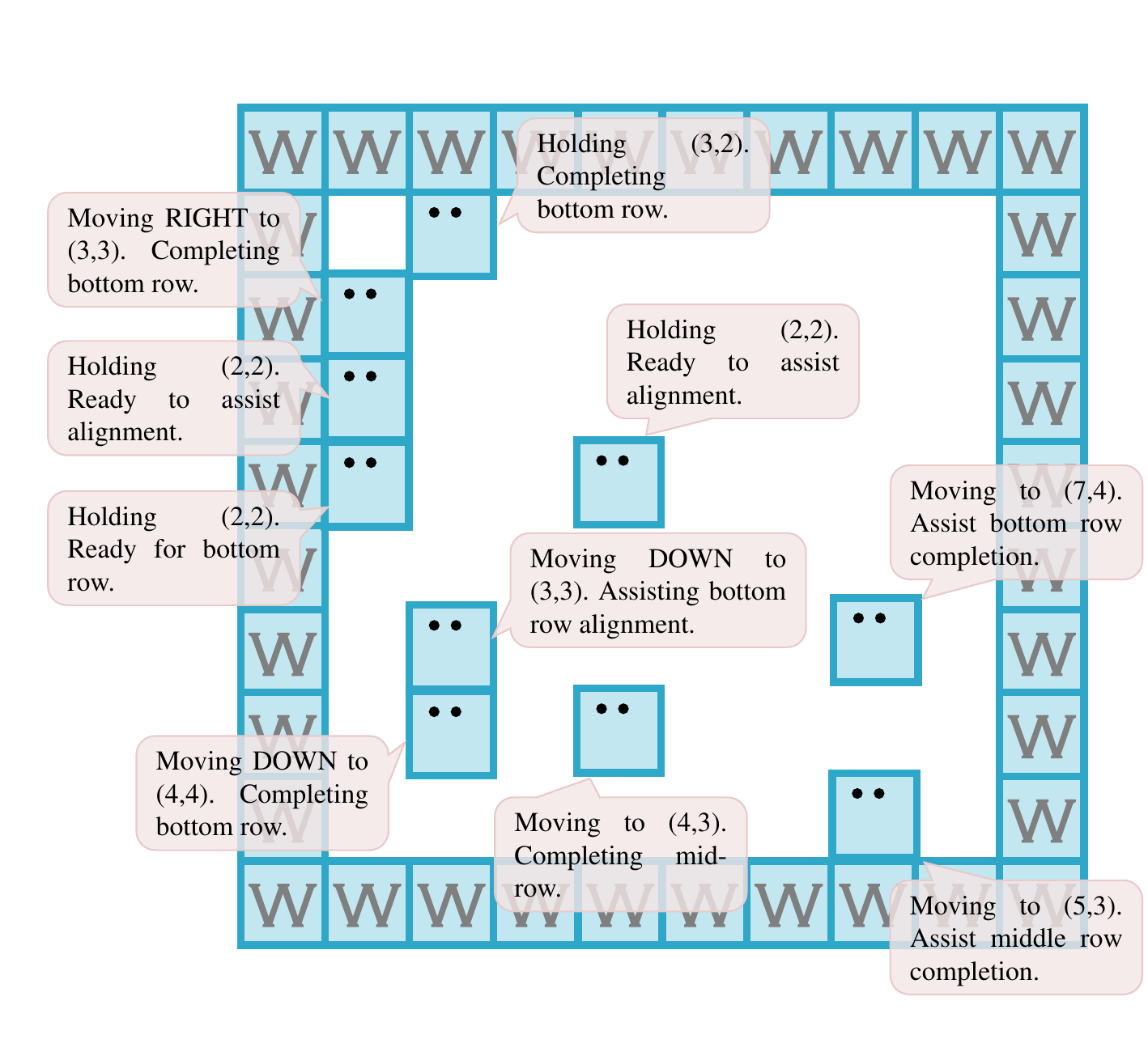}
    		\end{minipage}
    		\label{fig:swarmbench_50}
    	}
    % \vspace{-1em}
    \caption{Visualizing the evolution of message structures during the process of language emergence. We report the results of Qwen3-max on the Flocking task.}
    % \vspace{-1em}
    \label{fig:swarmbench_visualizatin}
\end{figure}

Fig. \ref{fig:swarmbench_visualizatin} illustrates how Dial2Lang enhances cooperation between agents in the Flocking task, as reflected by the evolution of message structures.
% Fig. \ref{fig:swarmbench_visualizatin} illustrates the evolution of communication messages among agents in the Flocking task. 
We see that, in the early stage (as shown in Fig. \ref{fig:swarmbench_0}), messages are highly heterogeneous, and some messages provide limited informational gain to other agents. For example, the utterance “move to edges, align corners” from the agent at position (2, 2) largely reiterates the task description and contributes minimal new information. After five rounds (in Fig. \ref{fig:swarmbench_50}), however, agents converge toward a more consistent linguistic structure, which in turn enhances coordination efficiency.

\end{document}